\documentclass[10pt,twocolumn,letterpaper]{article}
\usepackage[pagenumbers]{cvpr}

\ifdefined\pdfobjcompresslevel\pdfobjcompresslevel=0\fi
\ifdefined\pdfimageresolution\pdfimageresolution=300\fi
\usepackage[margin=1in]{geometry}
\usepackage[T1]{fontenc}
\usepackage{microtype}
\usepackage{graphicx}
\graphicspath{{figures/}}
\usepackage{booktabs}
\usepackage{xcolor}
\usepackage{colortbl}
\usepackage{array}
\usepackage[shortlabels,inline]{enumitem}
\usepackage{placeins}
\usepackage{amsmath,amssymb,mathtools}
\usepackage{bm}
\usepackage{float}
\usepackage{soul}

\setlist[itemize]{noitemsep,leftmargin=*,topsep=0.25em}
\setlist[enumerate]{noitemsep,leftmargin=*,topsep=0.25em}

\renewcommand{\floatpagefraction}{0.99}

\renewcommand{\dblfloatpagefraction}{0.99}

\definecolor{tabfirst}{rgb}{1, 0.7, 0.7}
\definecolor{tabsecond}{rgb}{1, 0.85, 0.7}
\definecolor{tabthird}{rgb}{1, 1, 0.7}
\newcommand{\first}{\cellcolor{tabfirst}}
\newcommand{\second}{\cellcolor{tabsecond}}
\newcommand{\third}{\cellcolor{tabthird}}
\DeclareRobustCommand{\hlbox}[2]{{\setlength{\fboxsep}{1pt}\colorbox{#1}{#2}}}

\makeatletter
\renewcommand{\paragraph}{%
  \@startsection{paragraph}{4}%
  {\z@}{-0.25em}{-0.5em}%
  {\normalfont\normalsize\bfseries}%
}
\makeatother

\definecolor{cvprblue}{rgb}{0.21,0.49,0.74}
\usepackage[pagebackref,breaklinks,colorlinks,allcolors=cvprblue]{hyperref}
\makeatletter
\DeclareRobustCommand{\suppref}[1]{\@ifundefined{r@#1}{supp.\ mat.}{\cref{#1}}}
\makeatother

\def\confName{CVPR}
\def\confYear{2027}

\newcommand{\method}{Grog3D\xspace}

\title{\method: 3D Grounded Generation of Complete Scenes from Sparse Views}
\author{Chinmay Talegaonkar$^{1^*,2}$\quad
Roman Shapovalov$^{1}$\quad
Andrea Vedaldi$^{1}$\quad
Tom Monnier$^{1}$\\
$^{1}$Reality Labs, Meta\qquad $^{2}$UC San Diego
}
\begin{document}
\twocolumn[{%
\renewcommand\twocolumn[1][]{#1}%
\maketitle
\begin{center}
\centering
\includegraphics[width=\linewidth]{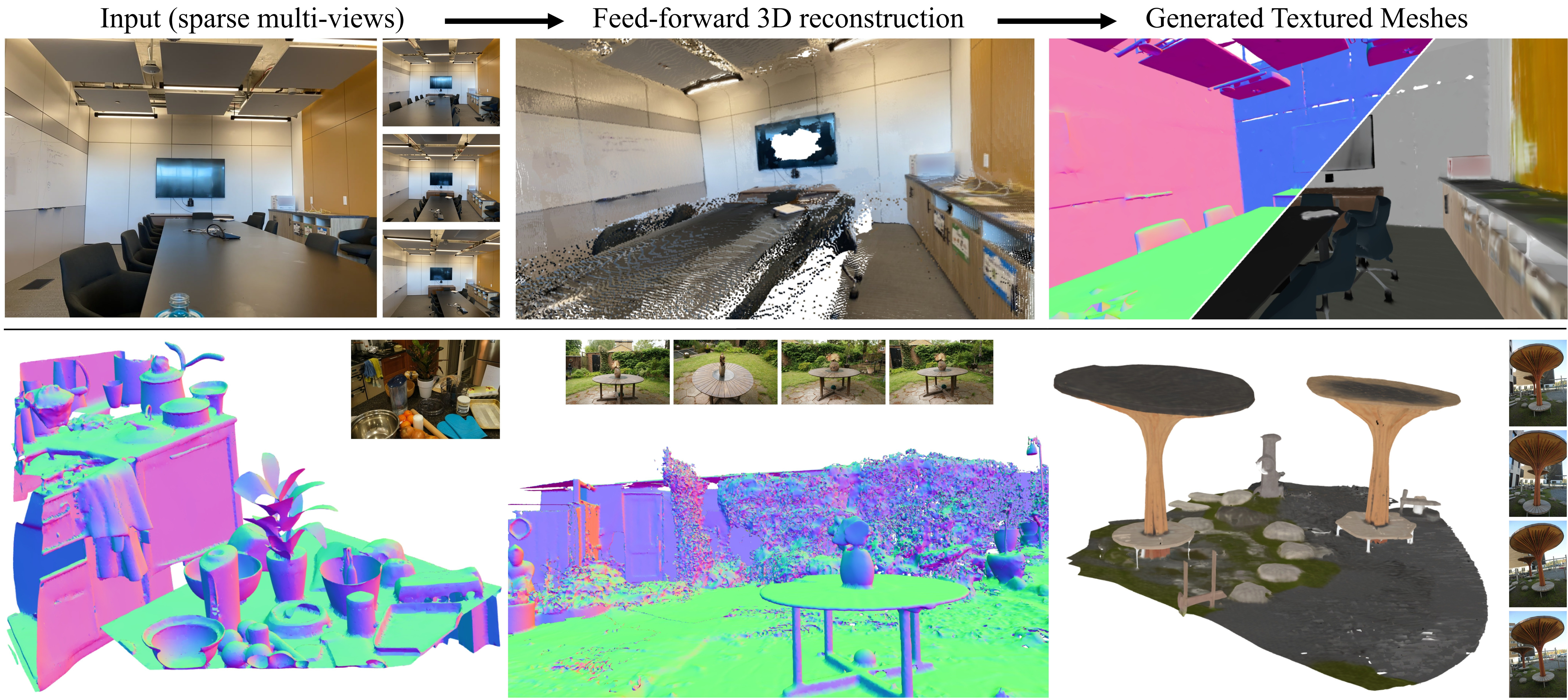}
\vspace{-2em}
\captionof{figure}{\textbf{From sparse views to complete 3D scene meshes.}
\textbf{Top:} Given sparse-view images (here from LLFF~\cite{mildenhall19local}) as input, \method first runs a feed-forward 3D reconstructor to compute a point cloud, which then grounds a 3D generator producing a complete textured 3D mesh. 
\textbf{Bottom:} Our method is flexible and robust to various settings, including single-view inputs (left) and more challenging outdoor data such as 4-view Mip-NeRF 360~\cite{barron22mip-nerf} (middle) or 4-view ETH3D~\cite{schops2017multi} (right).
}%
\label{fig:teaser}
\end{center}
\vspace{1em}
}]
{\renewcommand\thefootnote{*}\footnotetext{Work done during an internship at Meta.}}

\begin{abstract}
Reconstructing a complete 3D scene from images requires recovering what is visible and inferring what is not.
Feed-forward reconstructors recover visible parts but leave holes, whereas image-to-3D generators can infer missing geometry but mostly target single objects in single images.
We bridge the two with \method, which grounds a 3D generator in the points predicted by a feed-forward reconstructor, turning one or more unposed images into a complete, textured scene mesh.
We build on voxel-based generation, introducing a point-to-voxel encoder that aggregates fine geometric details from the points in a voxel, at a cost linear in the number of voxels.
We correct the generator's object-centric bias through reconstructor-aligned data preparation while training, eliminating the need for inference-time heuristics, and also improving generalizability.
Trained only on synthetic data, \method generalizes to real indoor and outdoor captures, achieving the best F1 on SCRREAM, ScanNet++, and Tanks \& Temples in sparse multi-view reconstruction.
Project page: \href{https://chinmay0301.github.io/grog3d}{\textcolor{magenta}{\texttt{chinmay0301.github.io/grog3d}}}
\end{abstract}

\section{Introduction}%
\label{sec:introduction}

Complete and accurate 3D scene reconstruction is a requirement of many applications in spatial understanding, robotics, and 3D content creation, where mesh quality is crucial for collision detection, physical simulation, and novel-view synthesis.
Recent feed-forward 3D reconstructors~\cite{wang24dust3r:,leroy24grounding,wang25vggt,keetha26mapanything:,lin25depth,wang26vggt-omega} build 3D scenes efficiently and robustly from one to hundreds of views, but their point-based nature only recovers the visible surface, leaving holes between points and in occluded regions (\cref{fig:teaser}, top).
Moreover, fusing the point maps predicted for each image typically results in duplicated surfaces and other artifacts.
Image-to-3D generators~\cite{xiang25native,hunyuan3d25hunyuan3d,wu25direct3d-s2:,team25sam-3d:-3dfy} are complementary: they output complete 3D shapes directly, and their strong prior over plausible geometry can complete unobserved regions.
However, they are optimized for reconstructing objects rather than scenes and typically accept a single image as input.

In this paper, we introduce \textbf{\method}, a 3D scene mesh generator combining the strengths of the two approaches.
Given one or more unposed images, \method generates a textured 3D mesh of the scene that not only faithfully reconstructs the observed regions but also plausibly completes the unseen ones. 
\method uses a feed-forward model to reconstruct the visible 3D scene geometry as a point cloud, which is then used to ground a 3D generator outputting a complete textured mesh. \method can also be viewed as a form of 3D completion: the reconstructed points provide a partial and noisy observation of the visible surfaces, which our grounded generator completes into a full scene mesh. Similar ideas have been explored in~\cite{schmid26genrecon:,zhang26worldrecon:,chen26anchorcomplete:,yenphraphai26building}, but we found two significant gaps that we address in this work.

The first gap is a \emph{statistical mismatch} between feed-forward 3D reconstructors, which are camera-centric, and 3D generators, which are object-centric.
Feed-forward reconstructors output points in the frame of a reference camera, whose orientation is arbitrary.
3D generators are instead trained on objects posed in a canonical frame, with predefined up and forward axes, which strongly biases them toward this frame.
Prior methods that fine-tune 3D generators on scenes~\cite{schmid26genrecon:,zhang26worldrecon:,yenphraphai26building} retain this object-centric bias by training on scenes expressed in a canonical, gravity-aligned frame.
However, this means that, at inference, they must still map feed-forward reconstructions into the object-centric frame using heuristics, such as predicting the upward direction~\cite{zhang26worldrecon:}, detecting the ground plane~\cite{yenphraphai26building}, or assuming that the input is already gravity-aligned~\cite{schmid26genrecon:}.
As we show in \cref{sec:exp:results}, these heuristics are fragile, especially on outdoor scenes.

Here, we suggest that the object-centric bias of 3D generators should instead be corrected at training time, so that no fragile statistical adaptation is required at inference.
We show that this correction reduces to critical changes in how the training data for the 3D generator is processed.
First, we fine-tune the 3D generator on indoor and outdoor scenes that retain the camera-centric bias of the 3D reconstructor.
Second, we go further and directly align the ground-truth meshes used to supervise the 3D generator to the output of the feed-forward 3D reconstructor itself.
Through this alignment, the generator learns to cope with the distortions and uncertainties of the specific reconstructor used.
Third, the spatial extent of the ground-truth meshes determines how much the generator completes: insufficient geometry encourages it to merely reproduce the visible surfaces, whereas excessive geometry encourages it to hallucinate unsupported content.
We therefore crop the meshes to the viewing frusta of the input images, retaining the occluded parts of objects, while discarding geometry that the images do not support, such as adjacent rooms.

The second gap \method addresses is the \emph{conditioning mechanism} used to pass information from the 3D reconstructor to the 3D generator.
We assume that the reconstructor outputs a point cloud and that the generator uses a voxel-based representation, as popularized by~\cite{wu16learning,ren23chi3:,xiang25structured,wu25direct3d-s2:,he25sparseflex:,li25sparc3d:}.
Prior voxel-based generators~\cite{schmid26genrecon:,chang26reconviagen:,yenphraphai26building} condition each voxel only on image features, which hurts spatial alignment of the generated geometry with the true multi-view reconstruction.
We instead condition each voxel directly on the reconstructed 3D points.
Taking inspiration from VecSet~\cite{zhang233dshape2vecset:}, we introduce a \emph{point-to-voxel encoder} to inject the information of the large point cloud into the more compact voxel representation with a generic and efficient cross-attention block, in which each voxel attends only to its own points.
This allows us to preserve details otherwise lost by global pooling, at a cost linear in the number of voxels.
We also extend the architecture to support multi-view inputs for better geometric consistency.

We build our model on the 3D object generator TRELLIS.2~\cite{xiang25native}, whose multi-stage voxel-based architecture we adapt to incorporate 3D point clouds from VGGT-$\Omega$~\cite{wang26vggt-omega} as conditioning.
We show that the same set of weights allows our model to generate both indoor and outdoor scene meshes from one or many views, balancing fidelity to the reconstruction with generative completion.
We compare our method to the state of the art on three benchmarks (SCRREAM~\cite{jung24scrream:}, ScanNet++~\cite{yeshwanth23scannet:}, Tanks and Temples~\cite{knapitsch17tanks}) and report 3D reconstruction scores that outperform competitors with multiple input views and remain competitive with specialized single-view methods given a single view.
Notably, we also improve over the VGGT-$\Omega$ point cloud used as input in both F1 and recall.
In contrast, methods that employ more aggressive completion without explicit point conditioning~\cite{schmid26genrecon:, zhang26world} lose geometric fidelity to the reconstructor outputs.
Agentic generators such as GPT-6.1 (Sol) are not 3D-grounded and thus produce plausible scenes that do not precisely match the true multi-view geometry.

\paragraph{Summary.} Our main contributions are threefold:
\begin{itemize}
\item Bridging the statistical gap between object-centric generators and camera-centric reconstructors during training through reconstructor-aligned data processing. 
\item A 3D scene generator grounded in the point cloud of a feed-forward reconstructor, with a local cross-attention that injects point conditioning into voxels at linear cost.
\item State-of-the-art F1 on two indoor benchmarks (SCRREAM, ScanNet++) and one outdoor benchmark (Tanks and Temples) with multiple views, and on ScanNet++ and Tanks and Temples with a single view.
\end{itemize}

\section{Related Work}%
\label{sec:related}

\paragraph{Feed-forward 3D reconstruction.}
DUSt3R~\cite{wang24dust3r:} and MASt3R~\cite{leroy24grounding} predict pairwise pointmaps, while multi-view models~\cite{wang25continuous,wang25vggt,wang26vggt-omega,yang25fast3r:,wang26pi3:,keetha26mapanything:,lin25depth} reconstruct cameras and geometry in a single forward pass.
NOVA3R~\cite{chen26nova3r} additionally predicts occluded surfaces, but all of these methods primarily output point clouds rather than meshes.
Depth fusion~\cite{guo25multi-view} and implicit surface optimization~\cite{yu22monosdf:} can recover meshes but do not complete unobserved regions.
Surflo~\cite{guedon26surflo:} generates surface points from VGGT reconstructions, but the meshes extracted from these points lack smoothness.
We instead condition a 3D generator on feed-forward reconstructions, producing smooth, complete meshes that preserve observed geometry.

\paragraph{3D object generation.}
Image-conditioned 3D generators~\cite{xiang25structured,xiang25native,hunyuan3d22025tencent,li25triposg:,team25sam-3d:-3dfy} are predominantly monocular and object-centric.
Recent works condition on multi-view images and point clouds~\cite{hu26axolotl3d:,siddiqui26shaper:,xia26points-to-3d:}, but do not directly scale to scenes.
VecSet~\cite{zhang233dshape2vecset:}-based conditioning~\cite{hu26axolotl3d:,siddiqui26shaper:} limits scene-scale detail, while coarse point conditioning~\cite{xia26points-to-3d:} discards fine geometry.
ReconViaGen~\cite{chang26reconviagen:} instead conditions on multi-view VGGT tokens for view-consistent object generation.
In contrast, we support scene-level generation with point-cloud conditioning while being robust to errors in the 3D reconstruction.

\paragraph{3D scene generation.}
World Tracing~\cite{zhang26world} and VolFill~\cite{ngo26volfill:} generate complete scenes from a single view using layered point representations and latent flow matching, respectively.
GenRecon~\cite{schmid26genrecon:} extends TRELLIS to multi-view scene generation using spatial chunks conditioned on image features, but relies on gravity-aligned point clouds for effective generation and is limited to indoor environments.
BuildRome~\cite{yenphraphai26building} supports indoor and outdoor scenes, but only from a single view.
Seen2Scene~\cite{meng26seen2scene:} trains a flow-matching model for indoor scene completion directly from partial real-world 3D scans.
Recent agentic approaches built on large language models such as GPT-6.1 (Sol) can also generate 3D scenes through programmatic modeling in Blender, but they require substantially longer inference times and lack explicit constraints on geometric alignment with the input observations.
We support multi-view scene generation across indoor and outdoor environments, combining detailed geometric conditioning with the high-fidelity mesh prior of TRELLIS.2~\cite{xiang25native}.

\paragraph{Combining feed-forward reconstruction and 3D generation.}
Two concurrent works condition TRELLIS.2~\cite{xiang25native} on feed-forward reconstructions for scene completion.
WorldRecon~\cite{zhang26worldrecon:} uses VGGT-$\Omega$~\cite{wang26vggt-omega} points and images to generate overlapping scene chunks in a normalized, gravity-aligned frame, injecting point tokens through cross-attention only in the sparse-structure stage.
AnchorComplete~\cite{chen26anchorcomplete:} combines global point tokens with observed voxel latents to complete partial reconstructions, without image conditioning.
Both methods are limited to indoor scenes.
MV-SAM3D~\cite{li26mv-sam3d:} fuses multiple views in the latent space of SAM 3D~\cite{team25sam-3d:-3dfy} without retraining, but generates scenes as compositions of individual objects.
In contrast, we use voxel-localized point conditioning with TRELLIS.2, operate in camera-centric coordinates, and support both indoor and outdoor scene generation.

\section{Method}%
\label{sec:method}

\begin{figure*}[t]
\centering
\includegraphics[width=0.9\linewidth]{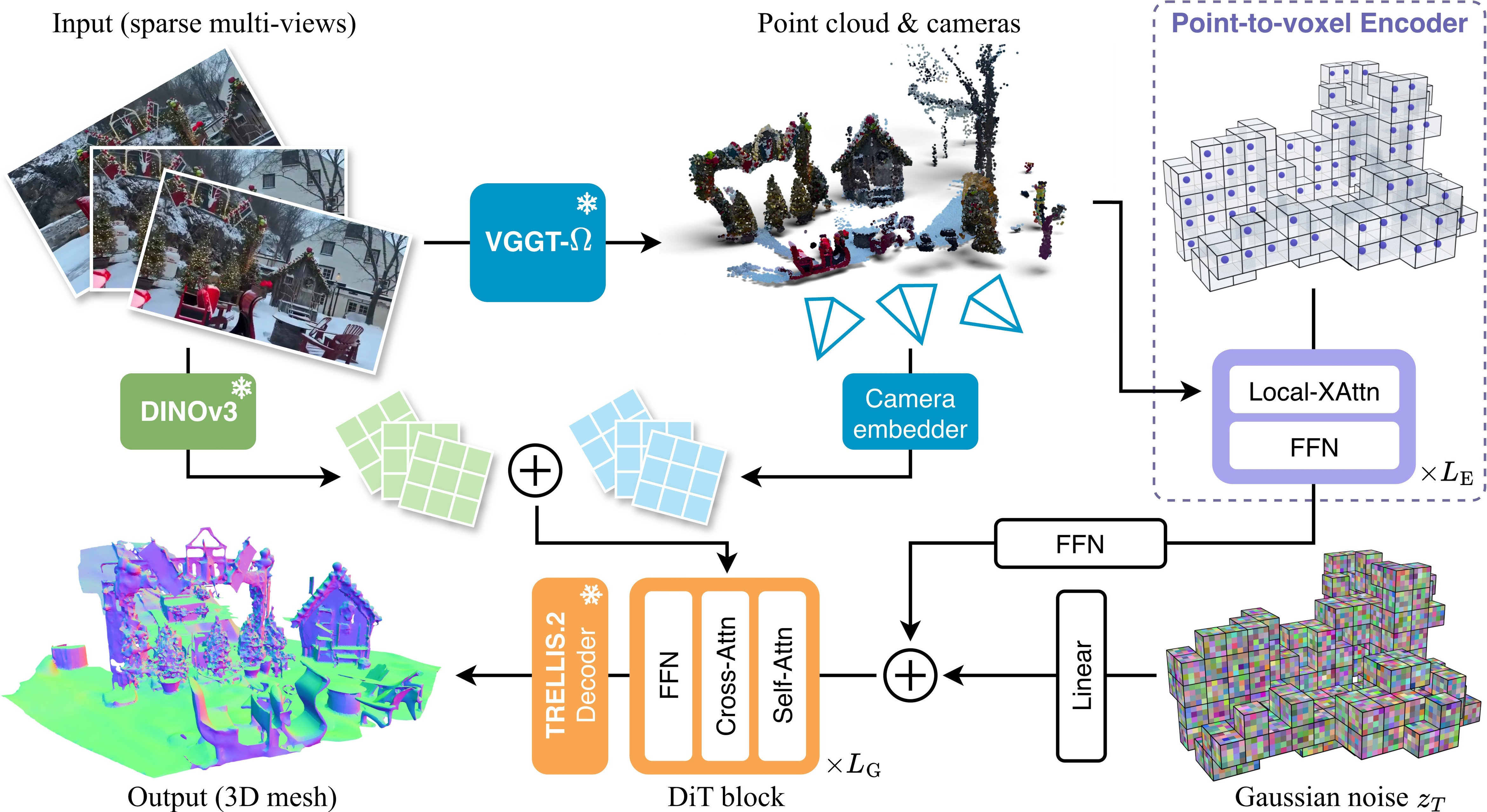}
\caption{\textbf{Overview.}
Given sparse input images, we run VGGT-$\Omega$ to predict a point cloud and per-view cameras (top).
A point-to-voxel encoder (right) transforms this point cloud into a voxel feature grid using a point-to-voxel encoder consisting of $L_E$ local cross-attention blocks, where each voxel only attends to its local points. 
Starting from a voxel-based Gaussian noise latent, our 3D grounded scene generator consisting of $L_G$ DiT blocks (bottom) produces a clean latent by conditioning on multi-view DINOv3 tokens summed with camera tokens and the voxel feature grid representing the 3D point cloud conditioning. The final output 3D mesh is produced by the TRELLIS.2 decoder.}%
\label{fig:method}
\end{figure*}

\newcommand{\vect}[1]{\mathbf{#1}}
\newcommand{\Mgt}{\mathcal{M}^{\mathrm{gt}}}
\newcommand{\Dgt}{\depth^{\mathrm{gt}}}
\newcommand{\ct}[1]{\sethlcolor{cyan}\hl{CT:#1}}

\newcommand{\mesh}{\mathbb{M}}
\newcommand{\image}{\vect{I}}
\newcommand{\conf}{\vect{C}}
\newcommand{\pixel}{\boldsymbol{u}}
\newcommand{\depth}{\vect{D}}
\newcommand{\camembed}{\vect{g}}
\newcommand{\cam}{\mathcal{C}}
\newcommand{\pointcloud}{\mathcal{P}}
\newcommand{\point}{\vect{p}}

Given one or more images of a scene, \method aims to reconstruct the observed 3D surfaces faithfully while plausibly completing unobserved geometry, expressing the result as a 3D mesh.
Formally, the input is a sparse set of $V$ unposed images $\mathcal{I} = \{\image_v\}_{v=0}^{V-1}$ of a scene and the goal is to recover a mesh $\mesh$ representing the surfaces of the scene within the union of the viewing frusta $\Pi = \bigcup_v \Pi_v$, where, for each image $\image_v$, the viewing frustum $\Pi_v$ is the 3D region projecting within its image bounds, truncated by near and far planes perpendicular to the optical axis.
Following 3D reconstruction conventions, the first image $\image_0$ is chosen as the reference view and we express the mesh in its reference frame $\cam_0$.

Our approach builds upon two key components, a feed-forward 3D point reconstructor and a voxel-based 3D generator, which we first review (\cref{sec:method:prelim}).
We then discuss our data-driven solution to correct the generator's object-centric bias (\cref{sec:method:data}).
Finally, we present our \emph{3D grounded scene generator} (\cref{sec:method:arch}) and provide training and inference details (\cref{sec:method:training}).
\Cref{fig:method} illustrates our inference pipeline. 

\subsection{Preliminaries}%
\label{sec:method:prelim}

\paragraph{Feed-forward 3D point reconstructor.}

Such a model processes the set of input views $\mathcal{I}$ and associates with each view $\image_v$ a depth map $\depth_v$
and camera parameters in the form of an embedding $\camembed_v$ encoding its pose relative to the reference view.
These outputs are combined to unproject the maps into a fused RGB point cloud $\pointcloud$, which is expressed in the reference frame $\cam_0$ up to an unknown scene-dependent global scale. We refer to this 3D point cloud $\pointcloud$ as the \emph{reconstructed points}.
In practice, we use VGGT-$\Omega$~\cite{wang26vggt-omega}, a 1B-parameter model with excellent performance, as our frozen reconstructor. In particular, it also predicts for each view a confidence map $\conf_v$, which we unproject and attach to our reconstructed points.

\paragraph{Voxel-based 3D generator.}

Such a model takes an image as input and stochastically produces a 3D object represented by a voxel grid, from which the 3D mesh is extracted.
Following standard conventions, the grid has resolution $R \times R\times R$ and spans the cube $[-1,1]^3$, into which training objects are scaled and canonically oriented ($y$ up, $z$ forward).
This object-centric normalization makes generation scale-invariant, but the output is neither aligned with the input image nor compatible with the arbitrary frame of a feed-forward reconstructor.

In practice, we build on TRELLIS.2~\cite{xiang25native}, a state-of-the-art object generator composed of three stages:
\emph{sparse structure generation} produces the coarse geometry in the form of a voxel occupancy grid; \emph{geometry generation} computes structured latents at the sparse occupied voxels, encoding finer geometric detail; and \emph{material generation} predicts the appearance conditioned on the geometry.
Importantly, all three stages rely on diffusion transformers (DiT)~\cite{peebles23scalable} sharing the same architecture design (DiT conditioned on DINOv3~\cite{simeoni26dinov3} image tokens through cross-attention) and training protocol (flow matching~\cite{lipman22flow}).

\subsection{Data-Driven Bias Correction}
\label{sec:method:data}

The generator's object-centric bias comes from its training data, so we correct it with a specialized data processing.
Specifically, we fine-tune the generator on indoor and outdoor collections of synthetic 3D mesh scenes (\eg, SAGE~\cite{xia26sage:}) and make their training targets consistent with the reconstructor's output through three design choices: we express them in the reference camera frame, align them to the reconstructed points, and crop them to the input view frusta.
We describe each choice next.

\paragraph{Camera-centric training targets.}

Prior 3D scene generators~\cite{schmid26genrecon:,zhang26worldrecon:,yenphraphai26building} normalize each training mesh by mapping each vertex $\vect{x}$ to $\hat{\vect{x}} = \vect{R}_c(\vect{x}-\vect{c})/s$, where $\vect{c}$ and $s$ are the center and half-extent of its bounding box and the rotation $\vect{R}_c$ brings it to a canonical, gravity-aligned orientation.
At inference, $\vect{R}_c$ must then be estimated from the reconstruction using fragile heuristics, \eg, floor detection~\cite{yenphraphai26building}.
Instead, we express the training targets directly in the reference frame $\cam_0$ of the reconstructor.
Specifically, given the world-to-camera pose $(\vect{R}_0,\vect{t}_0)$ of the reference view, each ground-truth vertex $\vect{x}$ becomes $\vect{x}_0=\vect{R}_0\vect{x}+\vect{t}_0$, and any point $\vect{x}_0$ in $\cam_0$, target vertex or reconstructed point, is mapped to the generator's grid by
\begin{equation}
\hat{\vect{x}} = \frac{2\,(\vect{x}_0-\vect{o})}{\ell}-\vect{1} \in [-1,1]^3,
\label{eq:cam_norm}
\end{equation}
where $\vect{o}$ and $\ell$ are the lower corner and side length of an axis-aligned bounding cube in $\cam_0$, computed from the ground truth during training and from the reconstructed points at inference.
\Cref{eq:cam_norm} involves no rotation: the grid axes are those of $\cam_0$, and the generated mesh returns to $\cam_0$ by inverting it.
As a result, no pre-processing of, or assumption about, the scene orientation is required at inference.

\paragraph{Ground-truth/reconstruction alignment.}
During training, we align each ground-truth mesh to the reconstructed points such that (i) the 3D points coincide with the occupied voxels and (ii) the generator learns to cope with the reconstructor's distortions.
Concretely, for single-view training, we compute on the fly the global scale that best aligns the ground-truth depth to the predicted depth. For multi-view training, because of small camera prediction errors, we found this strategy to be suboptimal and instead align the ground-truth scene using an offline anisotropic ICP.
In~\cref{tab:ablation}, we demonstrate that such an alignment is key to performance.

We use the reconstructed points as input to our generator such that it learns to deal with the reconstruction errors. However, for outdoor scene data, we found that the reconstructor outputs can be severely misaligned with the targets (see supplement), thus compromising multi-view fidelity. %
 We therefore use points derived from ground-truth depth for outdoor data, assigning synthetic confidence scores and perturbing depths near discontinuities to simulate common flying-pixel artifacts~\cite{wang26vggt-omega}, which qualitatively improves robustness on real outdoor captures (see supplement).
We validate this design in~\cref{tab:ablation}, where training on this mixture of reconstructed and ground-truth points greatly improves robustness to reconstruction errors. In particular, it outperforms training only on ground-truth points, as done by~\cite{yenphraphai26building}. 

\paragraph{Frustum cropping.}
Conditioning on 3D points turns scene generation into a 3D completion problem, which must stay well posed: overly ambiguous targets (\eg, unseen adjacent rooms) keep the generator from capturing their distribution.
We thus crop the targets to the input view frusta $\Pi$ with design choices specific to the scene type. For indoor scenes, we discard objects with less than 10\% of their surface in the frustum or fewer than 25 visible pixels, crop the others while keeping their occluded geometry, restrict walls, floors, and ceilings to the camera's depth limits, and remove redundant hidden surfaces.
For outdoor scenes, unbounded depths make frusta insufficient.
We crop objects (\eg, vehicles, vegetation), identified from semantic labels or an LLM-generated lexicon of object names, to depth limits derived from the ground-truth depth on a $16\times16$ grid per view, keeping their occluded parts, and keep background surfaces (\eg, roads, terrain, facades) only near visible geometry.
These heuristics, which handle diverse scene formats, were developed through agent-assisted iterations scored by geometric coverage, artifact metrics, and visual inspection.
For multi-view training, the crops of the selected views are merged into a single target, normalized with~\cref{eq:cam_norm}.

\begin{table*}[t]
\centering
{\footnotesize\setlength{\tabcolsep}{2.5pt}\setlength{\aboverulesep}{0pt}\setlength{\belowrulesep}{0pt}\renewcommand{\arraystretch}{1.05}%
\resizebox{\linewidth}{!}{
\begin{tabular}{lcccccccccccccccc}
\toprule
& \multicolumn{6}{c}{SCRREAM~\cite{jung24scrream:}} & \multicolumn{6}{c}{ScanNet++~\cite{yeshwanth23scannet:}} & \multicolumn{4}{c}{Tanks \& Temples~\cite{knapitsch17tanks}} \\
\cmidrule(lr){2-7} \cmidrule(lr){8-13} \cmidrule(lr){14-17}
& \multicolumn{2}{c}{ 1-view} & \multicolumn{2}{c}{8-view} & \multicolumn{2}{c}{16-view} & \multicolumn{2}{c}{1-view} & \multicolumn{2}{c}{8-view} & \multicolumn{2}{c}{16-view} & \multicolumn{2}{c}{1-view} & \multicolumn{2}{c}{16-view} \\
Method & F1$\uparrow$ & Rec$\uparrow$ & F1$\uparrow$ & Rec$\uparrow$ & F1$\uparrow$ & Rec$\uparrow$ & F1$\uparrow$ & Rec$\uparrow$ & F1$\uparrow$ & Rec$\uparrow$ & F1$\uparrow$ & Rec$\uparrow$ & F1$\uparrow$ & Rec$\uparrow$ & F1$\uparrow$ & Rec$\uparrow$ \\
\midrule

WTracing~\cite{zhang26world} & 0.435 & 0.691 & NA & NA & NA & NA & 0.660 & \third{0.614} & NA & NA & NA & NA & \third{0.558} & \third{0.442} & NA & NA \\
VolFill~\cite{ngo26volfill:} & \first{0.725} & \first{0.795} & NA & NA & NA & NA & \textcolor{gray}{0.820$^\ddagger$} & \textcolor{gray}{0.781$^\ddagger$} & NA & NA & NA & NA & 0.451 & 0.342 & NA & NA \\
BuildRome~\cite{yenphraphai26building} & 0.672 & \second{0.759} & NA & NA & NA & NA & \second{0.750} & \first{0.687} & NA & NA & NA & NA & \second{0.570} & \second{0.453} & NA & NA \\
GPT-6.1 (Sol) & 0.387 & 0.413 & 0.559 & 0.547 & 0.585 & 0.586 & -- & -- & -- & -- & 0.549 & 0.501 & -- & -- & 0.607 & 0.570 \\
Surflo~\cite{guedon26surflo:} & NA & NA & 0.608 & 0.593 & 0.691 & 0.682 & NA & NA & 0.750 & 0.694 & 0.749 & 0.698 & NA & NA & 0.819 & \second{0.776} \\
VGGT-$\Omega$~\cite{wang26vggt-omega} & 0.659 & 0.556 & \third{0.804} & \third{0.728} & \third{0.863} & \third{0.805} & 0.705 & 0.601 & 0.766 & 0.672 & 0.773 & 0.680 & 0.399 & 0.279 & \third{0.826} & \third{0.758} \\
VGGT-$\Omega$ (points)~\cite{wang26vggt-omega} & \third{0.677} & 0.546 & \second{0.827} & 0.726 & \second{0.884} & 0.804 & \third{0.729} & 0.607 & \third{0.806} & \third{0.703} & \third{0.817} & \third{0.716} & 0.393 & 0.272 & \second{0.837} & 0.753 \\
GenRecon~\cite{schmid26genrecon:} & 0.543 & 0.680 & 0.757 & \first{0.922} & 0.774 & \first{0.952} & 0.588 & 0.532 & \second{0.824} & \second{0.783} & \second{0.849} & \second{0.815} & -- & -- & 0.671 & 0.614 \\

\bf \method (ours) & \second{0.697} & \third{0.706} & \first{0.857} & \second{0.884} & \first{0.896} & \second{0.942} & \first{0.755} & \second{0.686} & \first{0.863} & \first{0.812} & \first{0.880} & \first{0.840} & \first{0.592} & \first{0.479} & \first{0.862} & \first{0.804} \\

\bottomrule

\end{tabular}}}
\caption{\textbf{Comparison to SOTA.}
We report F1 and recall scores on two indoor benchmarks (SCRREAM, ScanNet++) and one outdoor benchmark (Tanks \& Temples) using various numbers of input views. We use "NA" for not applicable (single-view methods, or Surflo where meshes are unavailable with a single view), "--" for not evaluated, and highlight \hlbox{tabfirst}{best}, \hlbox{tabsecond}{second}, and \hlbox{tabthird}{third} results per column. $^\ddagger$ indicates that VolFill is trained on ScanNet++, which is why its results are grayed and not ranked. 
}

\label{tab:nviews_scrream_scannetpp}
\end{table*}

\subsection{3D Grounded Scene Generator}%
\label{sec:method:arch}

We build our 3D grounded scene generator by conditioning a 3D object generator on the reconstructed points and fine-tuning it on synthetic scene data (\cref{sec:method:data}).
This design stems from a key observation: fine-tuned on the same scene data without point inputs, the generator reconstructs scenes far less accurately (see \cref{tab:trellis_finetune}).
We attribute this to data scarcity: synthetic 3D scene collections poorly cover the distribution of in-the-wild scene imagery, and
grounding the generator in the points of a reconstructor trained on far larger and more diverse data unlocks better generalization.
Concretely, we extend the voxel-based object generator TRELLIS.2~\cite{xiang25native} in two ways: (i) we condition it on the reconstructed points with a \emph{point-to-voxel encoder}, and (ii) extend it to support multiple input views.

\paragraph{Point-to-voxel encoder.}

\begin{figure}[t]
\centering
\includegraphics[width=\linewidth]{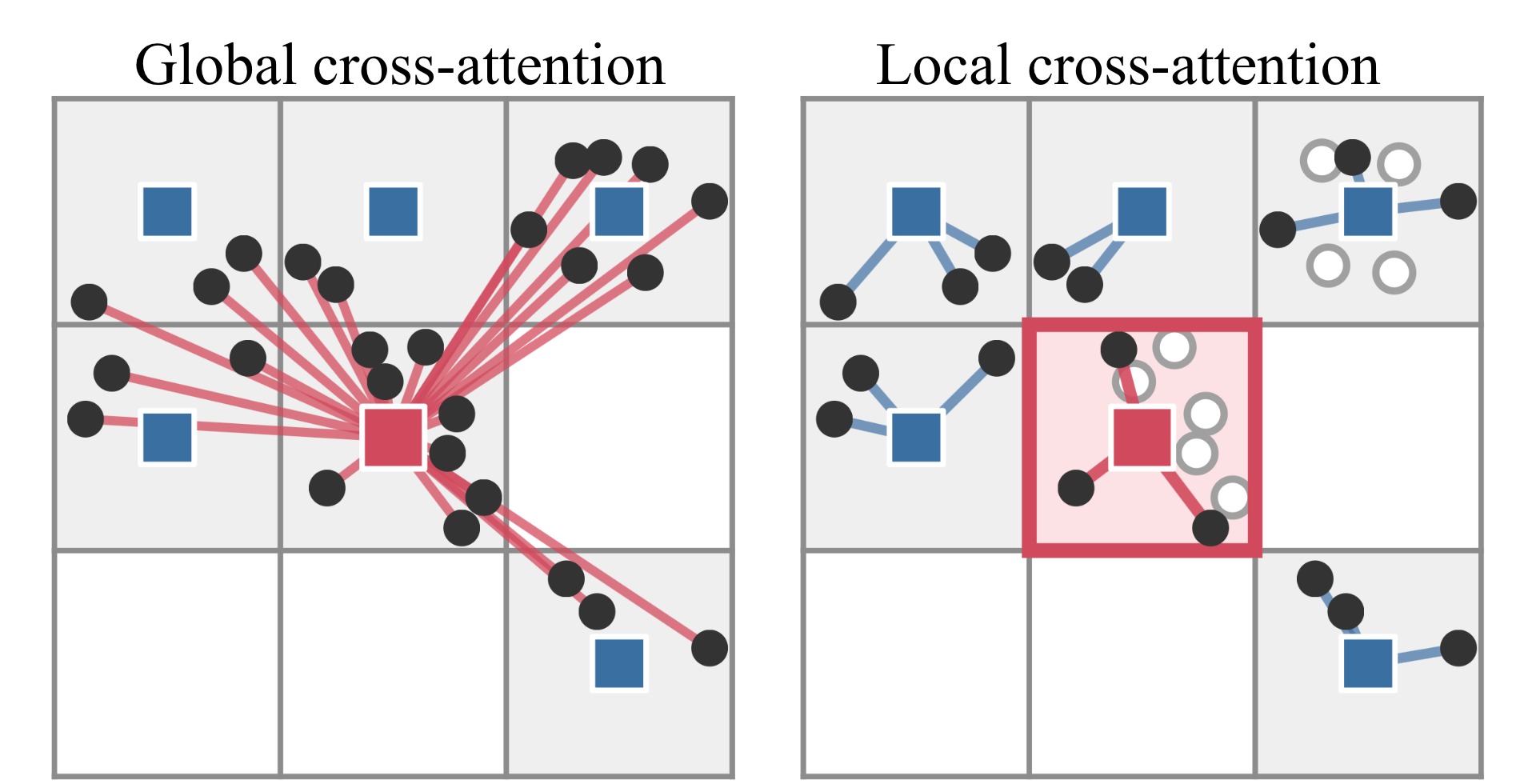}
\caption{\textbf{Global vs.\ local cross-attention.}
Compared to global cross-attention, our local cross-attention restricts each query voxel (square) to cross-attend to a capped point set (black dots) selected by FPS, 
hence preserving local details at a lower cost.}%
\label{fig:xattn}
\end{figure}

Our point-to-voxel encoder takes a dense point cloud $\pointcloud$ as input and produces a coarse voxel feature grid of resolution $R\times R\times R$ encoding the reconstructed points. It does so by retrieving the voxel center positions associated with the sparse structure being generated, and passing them as queries in an efficient \emph{local cross-attention} layer whose keys and values are computed from the point cloud.
\Cref{fig:xattn} illustrates the difference with a traditional (global) cross-attention.
Each point $i$ is represented by a feature vector
\[
\boldsymbol{\phi}_i = [\mathrm{PE}(\hat{\vect{x}}_i), \vect{r}_i,\, \hat{c}_i],
\quad
\hat{c}_i = \frac{\log\max(c_i,1)}{1+\log\max(c_i,1)},
\]
where $\mathrm{PE}(\hat{\vect{x}}_i)$ is a positional encoding of its normalized position $\hat{\vect{x}}_i$, $\vect{r}_i$ is its RGB color and $\hat{c}_i$ is its log-compressed predicted confidence $c_i$.
Since the point cloud is typically large ($|\pointcloud|= 1.3\textrm{M}$ for 5 views of size $512\times 512$), cross-attending to all points at once is slow and impractical as the number of input views increases. We thus implement a cross-attention module that operates locally within a voxel. First, the feature point cloud is voxelized at the resolution $R$, resulting in a variable-length 3D point set per voxel. Then, we use farthest-point sampling (FPS) to cap each point set at 1024 points. Finally, we run cross-attention per voxel. Each voxel center position is positionally encoded similar to $\hat{\vect{x}}_i$ and is used as a query cross-attending to the associated point set.
The resulting voxel features are added to the noise tokens after the DiT's input projection, through a zero-initialized output layer; voxels without points receive no update.

Unlike Surflo~\cite{guedon26surflo:}, which aggregates points into global latents, our cross-attention operates locally within each voxel, enabling high-resolution point conditioning with low memory overhead.
Since each voxel attends to at most 1024 points, the attention cost grows linearly with the number of voxels.
In~\cref{tab:ablation}, we show that our local cross-attention matches global attention in accuracy.

\paragraph{Multi-view conditioning.}
To support multiple input images, we concatenate the DINOv3 tokens from all $V$ views, which are cross-attended jointly without padding.
However, these tokens lack explicit information about their view identity and camera pose relative to $\cam_0$.
To provide this information, we project the per-view camera embedding $\camembed_v$ to a 1024-dimensional feature with an adapter MLP, and the resulting embedding is added to every DINOv3 token of the corresponding view.

\subsection{Training and Inference}%
\label{sec:method:training}

\paragraph{Training.}
Our training data comprises about 120K image--mesh pairs from SAGE~\cite{xia26sage:}, Infinigen~\cite{raistrick23infinite}, and a similar internal collection of artist-made indoor and outdoor scenes, each rendered from 10 views with per-view mesh crops.
These pairs are 80\% indoor and 20\% outdoor, which we rebalance to 60:40 during training, with 100 scenes held out for validation.
Starting from the pretrained TRELLIS.2 DiTs modified as in \cref{sec:method:arch}, we fine-tune the structure and geometry DiTs with the original flow-matching objective~\cite{xiang25native} in two stages.
Stage~A trains single-view generation ($V=1$) with point conditioning only, first on indoor scenes for 36K iterations, then on indoor and outdoor scenes for 30K iterations.
Stage~B trains on $V \sim \mathcal{U}\{1,\ldots,10\}$ sampled views, enabling multi-view conditioning while retaining single-view capabilities.
The material DiT is fine-tuned similarly, for 30K single-view then 30K multi-view iterations.

\paragraph{Inference.}
Given $V$ images, the reconstructor predicts depth maps, confidences, and camera embeddings.
We fuse the confidence-thresholded points of all views, compute their bounding cube, and sample the structure, geometry, and material DiTs in sequence, each conditioned on points, images, and the output of the preceding DiT. 

\paragraph{Chunked generation.}
To preserve fine details in large scenes, we also train on spatial chunks voxelized at the full $512^3$ resolution, sampled around objects or reference-view depth points.
At inference, we first generate a coarse mesh of the whole scene as a single chunk, whose sampled points complement the reconstructed points as global completion context.
We then split the scene into equal-sized, partially overlapping chunks~\cite{schmid26genrecon:,zhang26worldrecon:}, each with a reference view selected for visibility and coverage.
We take the union of their predicted occupancies and generate their geometry latents independently, averaging them in overlaps~\cite{bar-tal23multidiffusion:} before mesh decoding. More implementation details are provided in the supplement.

\section{Experiments}%
\label{sec:exp}%

\begin{figure*}[t]
\centering
\includegraphics[width=\linewidth]{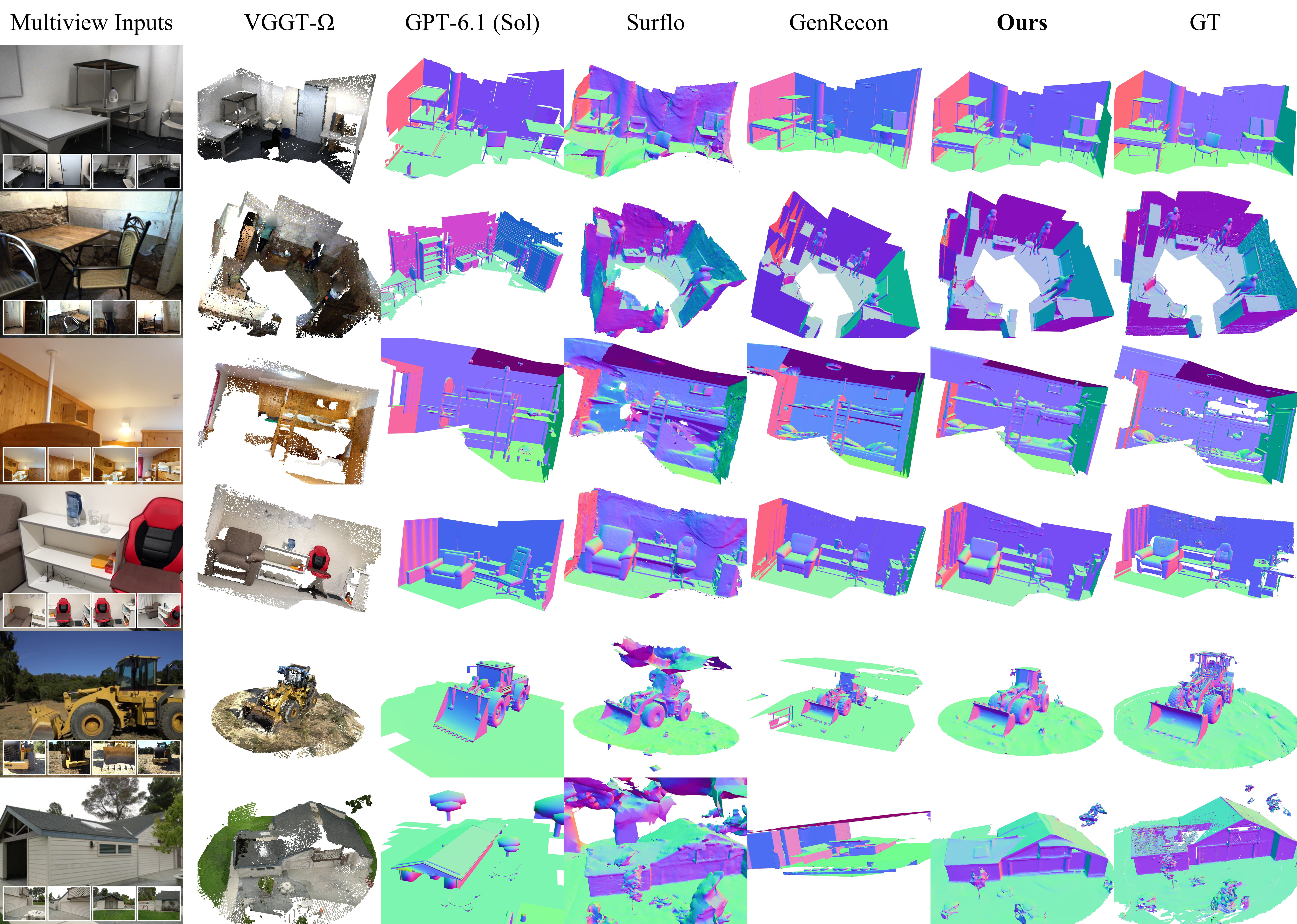}
\caption{\textbf{Qualitative comparison.} We show results on indoor (top four rows) and outdoor scenes (bottom two rows) using 16-view inputs.
Compared to competitors, \method achieves the best 3D reconstruction quality: GPT-6.1 does not align well with the scene geometry, 
Surflo shows stray-point artifacts and non-smooth walls and GenRecon outputs contain large artifacts on outdoor scenes.
}
\label{fig:qual}
\end{figure*}

\subsection{Experimental Setup}%
\label{sec:exp:setup}

\paragraph{Evaluation benchmarks and metrics.}%
\label{sec:exp:metrics}

We evaluate on unseen scenes: 11 from SCRREAM~\cite{jung24scrream:} and 20 from ScanNet++~\cite{yeshwanth23scannet:} (indoor), and 6 from Tanks and Temples~\cite{knapitsch17tanks} (outdoor).
Our method runs without chunking, except for single-view Tanks and Temples (9 chunks).
Following Surflo~\cite{guedon26surflo:}, we report Chamfer F1 after a similarity alignment~\cite{umeyama91least-squares} refined by anisotropic ICP, and recall (ground-truth-to-prediction coverage, as in~\cite{ngo26volfill:}) for completion.
Incomplete ground truth in ScanNet++ and Tanks and Temples can count completions as false positives, so we add background geometry to the latter's ground truth and, on both, use a hole-aware F1 that excludes unjudgeable predictions from precision.

\paragraph{Baselines.}%
\label{sec:exp:baselines}
We compare against single-view generative methods (BuildRome~\cite{yenphraphai26building}, VolFill~\cite{ngo26volfill:}, World Tracing~\cite{zhang26world}), multi-view methods (GenRecon~\cite{schmid26genrecon:}, Surflo~\cite{guedon26surflo:}, VGGT-$\Omega$~\cite{wang26vggt-omega}), and GPT-6.1 (Sol) writing Blender code from the input views.
VolFill, Surflo, and ours take VGGT-$\Omega$ points, and BuildRome VGGT-$\Omega$ depth (on Tanks and Temples, MoGe-3~\cite{kong26moge-3:} depth with its adaptive chunking).
GenRecon takes gravity-aligned VGGT-$\Omega$ points, as it performs poorly on camera-frame ones.
Point-based methods (Surflo, VolFill, World Tracing, VGGT-$\Omega$) are evaluated on meshes fused from their points; \cref{tab:nviews_scrream_scannetpp} also lists raw VGGT-$\Omega$ points.
We omit concurrent indoor-only works without public code~\cite{chen26anchorcomplete:,zhang26worldrecon:}.
More details and other point results are in the supplement.

\subsection{Results}%
\label{sec:exp:results}

\paragraph{Comparison to SOTA.} We perform a quantitative comparison to SOTA in~\Cref{tab:nviews_scrream_scannetpp}. With multiple input views, our method achieves the highest F1 on all three benchmarks,
and the highest recall except on SCRREAM, where GenRecon has higher recall but substantially lower F1.
Our method also improves over its input VGGT-$\Omega$ points in both F1 and recall in every setting, by plausibly completing occluded and sparsely observed geometry while preserving accuracy.
\Cref{fig:qual} illustrates these improvements qualitatively.
In particular, GPT-6.1 (Sol) produces visually appealing meshes that, however, are not faithful to the input views. It also takes about 30 min per scene, versus 30--60 s for ours on a single A100 GPU.
 
\begin{figure}[t]
\centering
\includegraphics[width=\linewidth]{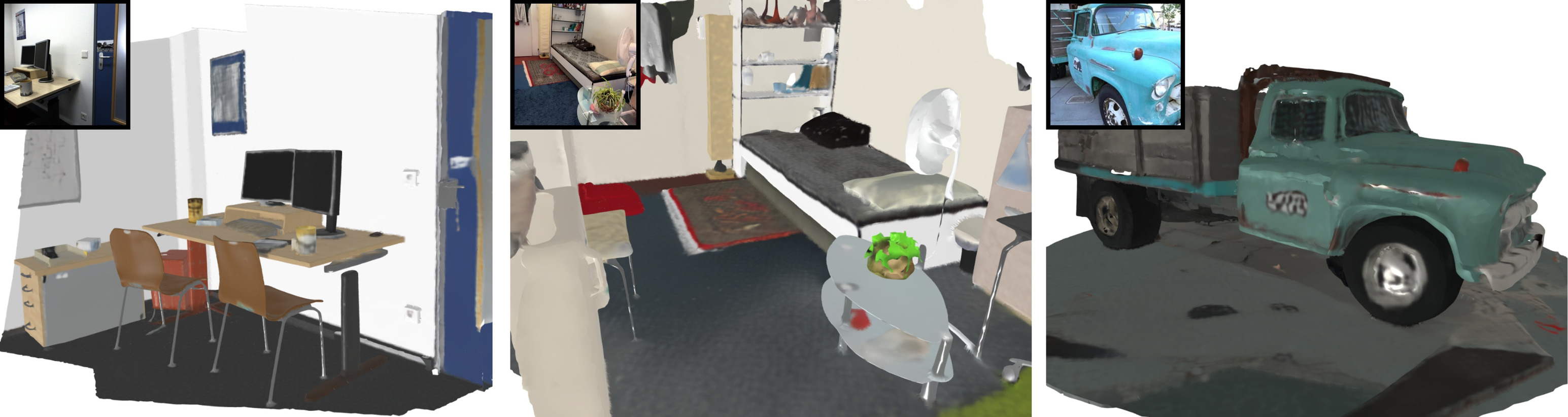}
\caption{\textbf{Textured reconstructions.} We use our multi-view material DiT with 16 input views (one view used as an inset) on scenes from SCRREAM, ScanNet++ and Tanks and Temples.
}%
\label{fig:textured}
\end{figure}

\paragraph{Single-view results.}
With one input view, the VGGT-$\Omega$ points are less reliable.
Nevertheless, our method improves on the input reconstruction and achieves the highest F1 on ScanNet++ among methods not trained on it; on SCRREAM, only the specialized single-view method VolFill scores higher.
On Tanks and Temples, where VGGT-$\Omega$ covers only a small part of the scene, chunked inference lets \method outperform all baselines.

\paragraph{Texture.}
The material DiT generates appearance conditioned on the geometry produced by the structure and geometry DiTs, with qualitative results shown in~\cref{fig:textured}. Note that the material DiT is trained primarily for albedo.

\subsection{Ablation Studies}%
\label{sec:exp:ablations}

\begin{table}[t]
\centering
\footnotesize
\setlength{\tabcolsep}{2.5pt}
\begin{tabular}{lcccc}
\toprule
& \multicolumn{2}{c}{SCRREAM} & \multicolumn{2}{c}{ScanNet++} \\
\cmidrule(lr){2-3}\cmidrule(lr){4-5}
Method & F1$\uparrow$ & Rec$\uparrow$ & F1$\uparrow$ & Rec$\uparrow$ \\
\midrule
\multicolumn{5}{l}{\emph{Single-view inference}} \\
TRELLIS.2~\cite{xiang25native} & 0.142 & 0.136 & 0.222 & 0.161 \\
\;\,+ Scene data fine-tuning & 0.639 & 0.674 & 0.553 & 0.468 \\
\;\,+ Multi-view conditioning & 0.683 & 0.728 & 0.552 & 0.476 \\
\;\,+ Point conditioning (= \method) & \textbf{0.815} & \textbf{0.838} & \textbf{0.714} & \textbf{0.634} \\
\midrule
\multicolumn{5}{l}{\emph{16-view inference}} \\
TRELLIS.2 + Scene data + Multi-view & 0.313 & 0.299 & 0.364 & 0.287 \\
\;\, + Point conditioning (= \method) & \textbf{0.896} & \textbf{0.942} & \textbf{0.880} & \textbf{0.840} \\
\bottomrule
\end{tabular}
\caption{\textbf{Key changes from TRELLIS.2 to \method.}
Starting from TRELLIS.2~\cite{xiang25native}, we successively add fine-tuning on our scene data, multi-view conditioning, and point conditioning.
}
\label{tab:trellis_finetune}
\end{table}

\begin{table}[t]
\centering
\footnotesize
\begin{tabular}{@{}lccc@{}}
\toprule
Variant & F1$\uparrow$ & IoU$\uparrow$ & TFLOPs \\
\midrule
\bf \method &\bf 0.781 &\underline{0.564} & $5.6$\\
\multicolumn{4}{@{}l}{\textit{Training data}} \\
\;\;w/o GT-to-VGGT-$\Omega$ alignment & 0.572 & 0.388 \\
\;\;w/o outdoor data & 0.730 & 0.526 \\
\;\;GT-depth input points only & 0.726 & 0.486 \\
\multicolumn{4}{@{}l}{\textit{Architecture}} \\
\;\;w/o camera embeddings & \underline{0.780} & 0.557 \\
\;\;Global cross-attention &\underline{0.780} &\bf 0.569 & $27.8$ \\
\;\;Channel concat.\ of mean features & 0.753 & 0.524 \\

\bottomrule
\end{tabular}
\caption{\textbf{Ablation study.} We change one element at a time from our structure DiT and report surface F1, voxel IoU scores and the forward cost of our point-to-voxel encoder (TFLOPs).
}
\label{tab:ablation}
\end{table}

\paragraph{From TRELLIS.2 to \method.}
In~\Cref{tab:trellis_finetune}, we evaluate the key components we build on top of vanilla TRELLIS.2~\cite{xiang25native} to obtain \method. Specifically, we fine-tune the released TRELLIS.2 structure and geometry DiTs for $30$K iterations each, on the same scene data used for training \method, and successively add our multi-view conditioning and point conditioning mechanisms.
Without points, the generator is far less accurate, showing that most of the gains come from grounding in the reconstructed points rather than fine-tuning on scene data.

\paragraph{Data-processing and architecture.} In~\Cref{tab:ablation}, we retrain the structure DiT with one component changed at a time and evaluate on 100 validation samples (half indoor/outdoor).
Aligning the ground-truth targets to the reconstructed points matters by far the most, but removing outdoor data or training only on ground-truth points also clearly hurts.
Our local cross-attention matches global attention at $5\times$ fewer TFLOPs, and adding the encoder output to the noise tokens beats channel-wise concatenation~\cite{ke24repurposing}.
Camera embeddings help only marginally, suggesting that the points carry much of the geometry. See the supplement for more ablations.

\begin{figure}[t]
\centering
\includegraphics[width=0.95\linewidth]{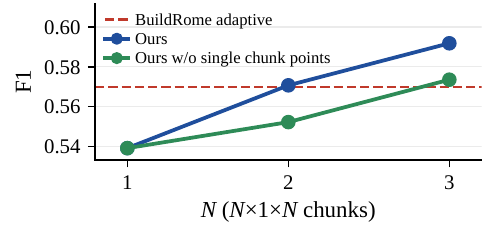}
\caption{\textbf{Chunked generation analysis.}
We increase the number of chunks used at inference and report F1 score in the single-view outdoor setup.
}%
\label{fig:tile_ablation}
\end{figure}

\begin{figure}[t]
\centering
\includegraphics[width=\linewidth]{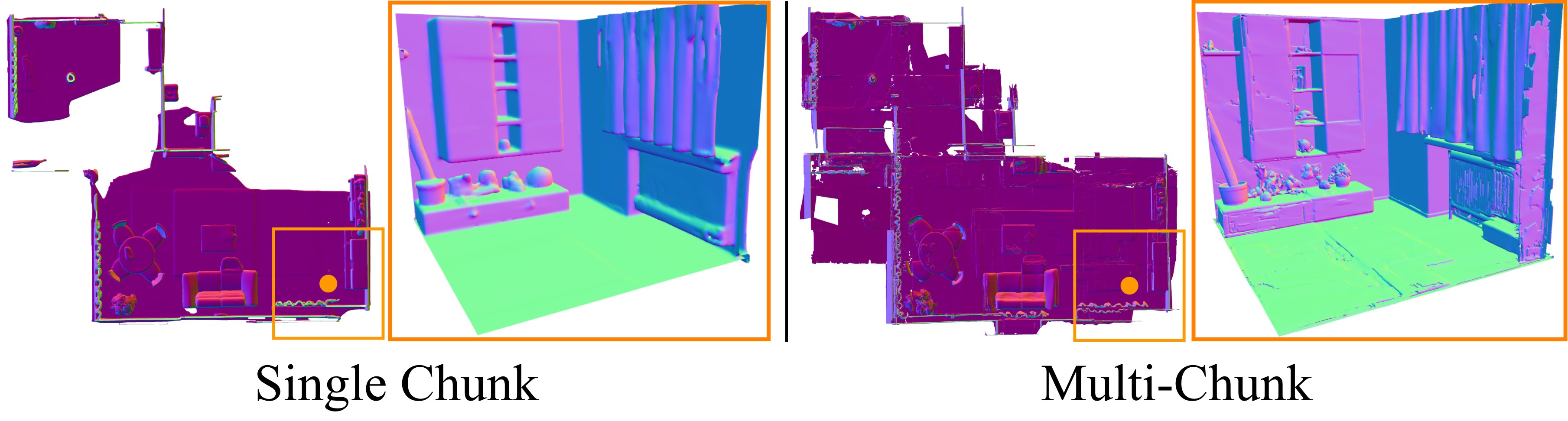}
\caption{\textbf{Single-chunk vs.\ multi-chunk inference.}
Multi-chunk generation recovers more of the scene layout (top-down views) and finer details, \eg, the objects on the shelves (insets).}%
\label{fig:chunking_qual}
\end{figure}

\paragraph{Chunked generation.}
\Cref{fig:tile_ablation} shows the positive impact of two key contributions on the  single-view setting: (i) chunked generation, and (ii) adding points from a first single-chunk prediction. Intuitively, the latter provides global context and a more complete prior than VGGT-$\Omega$ points.
Note that for multiple views, chunking offers limited quantitative gains on the evaluated outdoor scenes in Tanks and Temples. However,  it can recover local details that single-chunk inference smooths out, as shown on a ScanNet++ scene in \Cref{fig:chunking_qual}.

\section{Conclusion and Limitations}%
\label{sec:limitations}

We presented \method, which conditions a 3D generator on VGGT-$\Omega$ points to produce, from one or more images, textured scene meshes that stay within the input camera frusta and plausibly complete unobserved geometry.
It outperforms multi-view baselines and, from a single view, is competitive with or surpasses specialized single-view methods.
\method could also enhance 3D generation abilities of coding agents.
However, our method still has limitations, such as remaining holes in the geometry, especially outdoors.
\method also produces a single monolithic scene mesh, whereas many applications require separation into individual objects and components.

% \section*{LLM usage statement}
% The authors  reviewed all LLM-assisted content for accuracy.

{
\small
\bibliographystyle{ieeenat_fullname}
\bibliography{vedaldi,references}
}
\clearpage
\appendix

\maketitlesupplementary
\renewcommand{\floatpagefraction}{0.7}
\renewcommand{\dblfloatpagefraction}{0.7}
\setcounter{dbltopnumber}{4}
We broadly organize the supplement as follows.
\Cref{supp:ablations} outlines additional ablations: \cref{supp:val_ablations} gives per-domain results for ablations from our main paper.
\Cref{supp:results} reports additional comparisons, namely point-based baselines, GenRecon with and without gravity alignment, depth-fusion baselines, and chunked generation with multiple views.
\Cref{supp:qual} presents additional qualitative results.
Finally, \Cref{supp:details} provides implementation details, including data processing (\cref{supp:data}), modifications to the TRELLIS.2 architecture and associated training and inference settings (\cref{supp:arch}), and the evaluation protocol along with additional baseline results (\cref{supp:eval}).

\begin{figure*}[!t]
\centering
\includegraphics[width=0.9\linewidth]{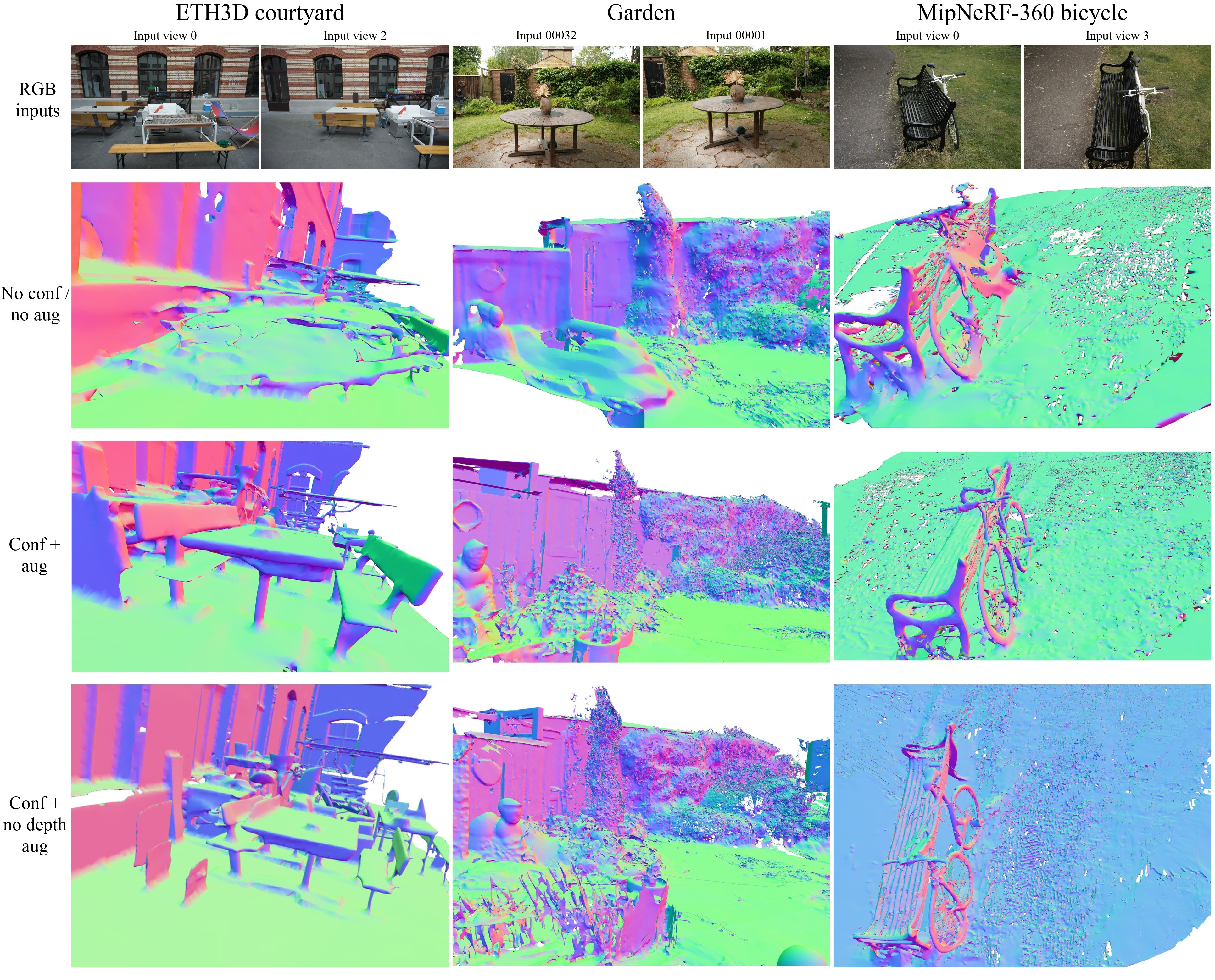}
\caption{\textbf{Effect of point confidence and flying-pixel depth augmentation} on outdoor scenes from ETH3D~\cite{schops2017multi} and Mip-NeRF 360~\cite{barron22mip-nerf} (normal-shaded; two of the input views are shown per scene).
The mesh rows show no confidence/no augmentation, confidence with augmentation, and confidence without flying-pixel depth augmentation, respectively.
Without confidence and augmentation, the model oversmooths or distorts structures such as the tables, benches, and bicycle, which our model, trained with point confidence and flying-pixel depth augmentation, recovers.
Viewpoints differ between renders, so this is a qualitative rather than exact camera-matched comparison.}%
\label{fig:supp:conf_aug}
\end{figure*}

\paragraph{References from the main paper.}
The main paper refers to this supplement in \cref{sec:method:data} (\cref{fig:supp:outdoor_alignment}, \cref{fig:supp:conf_aug}), \cref{sec:method:training} (\cref{supp:chunking}), \cref{sec:exp:baselines} (\cref{tab:supp:genrecon_gravity}, \cref{tab:supp:points}, \cref{supp:eval}), \cref{sec:exp:results} (\cref{tab:supp:fusion}), and \cref{sec:exp:ablations} (\cref{supp:val_ablations}).

\FloatBarrier

\section{Additional Ablation Studies}%
\label{supp:ablations}

\subsection{Architectural and Data Ablations}%
\label{supp:val_ablations}

We give per-domain (indoor and outdoor) results for the structure-DiT ablations reported in \cref{sec:exp:ablations}, on the same $100$ validation samples, reporting voxel IoU and surface F1 at $1\%$ of the ground-truth diagonal (\cref{tab:supp:val_arch,tab:supp:val_data}).

\paragraph{Confidence ablation.}
Removing point confidence or flying-pixel depth augmentation does not reduce these synthetic scores, but removing both degrades reconstructions of real outdoor scenes (\cref{fig:supp:conf_aug}). For this ablation, we train the structure DiT for $30$K iterations; we remove confidence conditioning while keeping the same architecture by fixing the confidence to $0.5$ for every point.

\section{Additional Baseline Comparisons}%
\label{supp:results}

\begin{table}[t]
\centering
\footnotesize
\setlength{\tabcolsep}{3pt}
\resizebox{\linewidth}{!}{
\begin{tabular}{@{}lcccccc@{}}
\toprule
& \multicolumn{3}{c}{IoU$\uparrow$} & \multicolumn{3}{c}{F1$\uparrow$} \\
\cmidrule(lr){2-4}\cmidrule(lr){5-7}
Variant & All & Indoor & Outdoor & All & Indoor & Outdoor \\
\midrule
\method & 0.564 & 0.760 & 0.369 & 0.781 & 0.944 & 0.619 \\
w/o point confidence & \textbf{0.570} & 0.767 & \textbf{0.373} & \textbf{0.788} & 0.947 & \textbf{0.629} \\
w/o camera embeddings & 0.557 & 0.757 & 0.358 & 0.780 & 0.943 & 0.617 \\
Global cross-attention & 0.569 & \textbf{0.777} & 0.361 & 0.780 & \textbf{0.951} & 0.609 \\
Channel concat.\ of mean features & 0.524 & 0.731 & 0.318 & 0.753 & 0.933 & 0.573 \\
\bottomrule
\end{tabular}}

\caption{\textbf{Architecture ablations} of our structure DiT on $100$ validation samples (50\% indoor, 50\% outdoor).
Local cross-attention matches global cross-attention and outperforms channel concatenation of mean features.}%
\label{tab:supp:val_arch}
\end{table}

\begin{table}[t]
\centering
\footnotesize
\setlength{\tabcolsep}{3pt}
\resizebox{\linewidth}{!}{
\begin{tabular}{@{}lcccccc@{}}
\toprule
& \multicolumn{3}{c}{IoU$\uparrow$} & \multicolumn{3}{c}{F1$\uparrow$} \\
\cmidrule(lr){2-4}\cmidrule(lr){5-7}
Variant & All & Indoor & Outdoor & All & Indoor & Outdoor \\
\midrule
\method & 0.564 & 0.760 & \textbf{0.369} & 0.781 & 0.944 & 0.619 \\
w/o GT-to-VGGT-$\Omega$ alignment & 0.388 & 0.698 & 0.078 & 0.572 & 0.921 & 0.223 \\
w/o outdoor data & 0.526 & 0.775 & 0.277 & 0.730 & \textbf{0.949} & 0.511 \\
GT-depth input points only & 0.486 & 0.613 & 0.359 & 0.726 & 0.838 & 0.613 \\
w/o outdoor flying-pixel augmentation & \textbf{0.571} & \textbf{0.779} & 0.363 & \textbf{0.787} & \textbf{0.949} & \textbf{0.626} \\
\bottomrule
\end{tabular}}

\caption{\textbf{Training data ablations} of our structure DiT on $100$ validation samples (50\% indoor, 50\% outdoor).
Removing the GT-to-VGGT-$\Omega$ alignment causes the largest drop, especially outdoors; outdoor data is essential for outdoor scenes, and training on reconstructed rather than GT-depth points is essential.}%
\label{tab:supp:val_data}
\end{table}

\begin{table*}[t]
\centering
{\footnotesize\setlength{\tabcolsep}{2.5pt}\setlength{\aboverulesep}{0pt}\setlength{\belowrulesep}{0pt}\renewcommand{\arraystretch}{1.05}
\begin{tabular}{lcccccccccccccccc}
\toprule
& \multicolumn{6}{c}{SCRREAM} & \multicolumn{6}{c}{ScanNet++} & \multicolumn{4}{c}{T\&T} \\
\cmidrule(lr){2-7} \cmidrule(lr){8-13} \cmidrule(lr){14-17}
& \multicolumn{2}{c}{1-view} & \multicolumn{2}{c}{8-view} & \multicolumn{2}{c}{16-view} & \multicolumn{2}{c}{1-view} & \multicolumn{2}{c}{8-view} & \multicolumn{2}{c}{16-view} & \multicolumn{2}{c}{1-view} & \multicolumn{2}{c}{16-view} \\
Method & F1$\uparrow$ & Rec$\uparrow$ & F1$\uparrow$ & Rec$\uparrow$ & F1$\uparrow$ & Rec$\uparrow$ & F1$\uparrow$ & Rec$\uparrow$ & F1$\uparrow$ & Rec$\uparrow$ & F1$\uparrow$ & Rec$\uparrow$ & F1$\uparrow$ & Rec$\uparrow$ & F1$\uparrow$ & Rec$\uparrow$ \\
\midrule
WTracing~\cite{zhang26world} & 0.419 & 0.608 & NA & NA & NA & NA & 0.623 & 0.556 & NA & NA & NA & NA & \second{0.545} & \third{0.420} & NA & NA \\

VolFill~\cite{ngo26volfill:} & \first{0.698} & \third{0.699} & NA & NA & NA & NA & \textcolor{gray}{0.689$^\ddagger$} & \textcolor{gray}{0.660$^\ddagger$} & NA & NA & NA & NA & 0.348 & 0.268 & NA & NA \\
Surflo~\cite{guedon26surflo:} & 0.641 & \first{0.817} & \third{0.751} & \second{0.726} & \third{0.807} & \third{0.781} & \third{0.710} & \first{0.777} & \second{0.821} & \second{0.762} & \second{0.818} & \second{0.756} & \third{0.519} & \second{0.449} & \third{0.822} & \second{0.755} \\

VGGT-$\Omega$~\cite{wang26vggt-omega} & \third{0.677} & 0.546 & \second{0.827} & \second{0.726} & \second{0.884} & \second{0.804} & \second{0.729} & \third{0.607} & \third{0.806} & \third{0.703} & \third{0.817} & \third{0.716} & 0.393 & 0.272 & \second{0.837} & \third{0.753} \\
\midrule

\bf Ours (mesh) & \second{0.697} & \second{0.706} & \first{0.857} & \first{0.884} & \first{0.896} & \first{0.942} & \first{0.755} & \second{0.686} & \first{0.863} & \first{0.812} & \first{0.880} & \first{0.840} & \first{0.592} & \first{0.479} & \first{0.862} & \first{0.804} \\
\bottomrule
\end{tabular}}
\caption{\textbf{Point outputs of point-based baselines.} \method achieves state-of-the-art results in most categories when compared with the baselines directly on their predicted points.
Same benchmarks and metrics as \cref{tab:nviews_scrream_scannetpp}.
$^\ddagger$VolFill is trained on ScanNet++, hence these results are grayed and not ranked.
\hlbox{tabfirst}{Best}, \hlbox{tabsecond}{second}, and \hlbox{tabthird}{third} results are highlighted per column. 
NA\@: unavailable.}%
\label{tab:supp:points}
\end{table*}

\label{supp:results:points}
\paragraph{Point outputs of point-based baselines.}
\Cref{tab:supp:points} evaluates the predicted points of the point-based baselines directly, rather than meshes derived from them (\cref{supp:baseline_meshing}).
Our meshes still achieve the highest F1 in every multi-view setting and on single-view ScanNet++ and Tanks and Temples~\cite{knapitsch17tanks} (T\&T), while Surflo's points have higher recall with a single view on SCRREAM and ScanNet++.

\label{supp:results:genrecon}
\begin{table}[!htbp]
\centering
{\footnotesize\setlength{\tabcolsep}{2.5pt}\setlength{\aboverulesep}{0pt}\setlength{\belowrulesep}{0pt}\renewcommand{\arraystretch}{1.05}
\resizebox{\linewidth}{!}{%
\begin{tabular}{lcccccccccccccc}
\toprule
& \multicolumn{6}{c}{SCRREAM} & \multicolumn{6}{c}{ScanNet++} & \multicolumn{2}{c}{T\&T} \\
\cmidrule(lr){2-7} \cmidrule(lr){8-13} \cmidrule(lr){14-15}
& \multicolumn{2}{c}{1-view} & \multicolumn{2}{c}{8-view} & \multicolumn{2}{c}{16-view} & \multicolumn{2}{c}{1-view} & \multicolumn{2}{c}{8-view} & \multicolumn{2}{c}{16-view} & \multicolumn{2}{c}{16-view} \\
Method & F1$\uparrow$ & Rec$\uparrow$ & F1$\uparrow$ & Rec$\uparrow$ & F1$\uparrow$ & Rec$\uparrow$ & F1$\uparrow$ & Rec$\uparrow$ & F1$\uparrow$ & Rec$\uparrow$ & F1$\uparrow$ & Rec$\uparrow$ & F1$\uparrow$ & Rec$\uparrow$ \\
\midrule
GenRecon (camera frame) & 0.310 & 0.331 & 0.455 & 0.488 & 0.456 & 0.479 & 0.385 & 0.315 & 0.435 & 0.352 & 0.417 & 0.338 & 0.452 & 0.363 \\
GenRecon (gravity-aligned) & 0.543 & \second{0.680} & 0.757 & \first{0.922} & 0.774 & \second{0.952} & 0.588 & 0.532 & 0.824 & 0.783 & 0.849 & 0.815 & 0.671 & 0.614 \\
Ours (gravity-aligned) & \second{0.673} & 0.673 & \first{0.860} & \second{0.901} & \first{0.904} & \first{0.953} & \second{0.706} & \second{0.629} & \second{0.861} & \second{0.807} & \first{0.890} & \first{0.844} & \second{0.859} & \first{0.806} \\

\bf Ours (camera frame) & \first{0.697} & \first{0.706} & \second{0.857} & 0.884 & \second{0.896} & 0.942 & \first{0.755} & \first{0.686} & \first{0.863} & \first{0.812} & \second{0.880} & \second{0.840} & \first{0.862} & \second{0.804} \\
\bottomrule
\end{tabular}}}
\caption{\textbf{GenRecon on gravity-aligned point clouds.}
GenRecon performs poorly on camera-frame point clouds and needs gravity alignment, whereas our unchanged model performs well in both orientations and outperforms gravity-aligned GenRecon in F1 in every setting.
\hlbox{tabfirst}{Best} and \hlbox{tabsecond}{second} results are highlighted per column.}%
\label{tab:supp:genrecon_gravity}
\end{table}

\paragraph{Gravity-aligned GenRecon.}
GenRecon~\cite{schmid26genrecon:} performs poorly on camera-frame point clouds, so the main paper and this supplement run it on gravity-aligned point clouds, with the $z$ axis pointing vertically before chunking (\cref{tab:supp:genrecon_gravity}).
Gravity-aligned GenRecon reaches a higher recall than our method on SCRREAM with multiple views but generates substantial geometry that is not in the scene, so its F1 is much lower; our method, which needs no gravity alignment, achieves a higher F1 than GenRecon in every setting.
Our model also does not depend on the input frame: evaluated without retraining on the same gravity-aligned point clouds as GenRecon, it outperforms gravity-aligned GenRecon in F1 in every setting.
On SCRREAM, this advantage comes from precision, which is $0.18$--$0.24$ higher, while recall is similar.

\label{supp:results:fusion}
\begin{table}[!htbp]
\centering
{\footnotesize\setlength{\tabcolsep}{2.5pt}\setlength{\aboverulesep}{0pt}\setlength{\belowrulesep}{0pt}\renewcommand{\arraystretch}{1.05}
\resizebox{\linewidth}{!}{
\begin{tabular}{lcccccccccc}
\toprule
& \multicolumn{4}{c}{SCRREAM} & \multicolumn{4}{c}{ScanNet++} & \multicolumn{2}{c}{T\&T} \\
\cmidrule(lr){2-5} \cmidrule(lr){6-9} \cmidrule(lr){10-11}
& \multicolumn{2}{c}{8-view} & \multicolumn{2}{c}{16-view} & \multicolumn{2}{c}{8-view} & \multicolumn{2}{c}{16-view} & \multicolumn{2}{c}{16-view} \\
Method & F1$\uparrow$ & Rec$\uparrow$ & F1$\uparrow$ & Rec$\uparrow$ & F1$\uparrow$ & Rec$\uparrow$ & F1$\uparrow$ & Rec$\uparrow$ & F1$\uparrow$ & Rec$\uparrow$ \\
\midrule
FineRecon~\cite{stier23finerecon:} & \third{0.685} & \second{0.720} & \third{0.736} & \second{0.811} & \second{0.756} & \third{0.658} & \third{0.784} & \third{0.687} & \second{0.738} & \second{0.622} \\
Murre~\cite{guo25multi-view} & \second{0.758} & \third{0.687} & \second{0.849} & \third{0.783} & \third{0.748} & \second{0.670} & \second{0.802} & \second{0.730} & \third{0.579} & \third{0.451} \\

\bf Ours & \first{0.857} & \first{0.884} & \first{0.896} & \first{0.942} & \first{0.863} & \first{0.812} & \first{0.880} & \first{0.840} & \first{0.862} & \first{0.804} \\
\bottomrule
\end{tabular}}}
\caption{\textbf{Comparison with depth-fusion methods.}
We outperform depth-fusion-based methods Murre and FineRecon. Both methods fuse depth from multiple views, so we report 8 and 16 views only.
\hlbox{tabfirst}{Best}, \hlbox{tabsecond}{second}, and \hlbox{tabthird}{third} results are highlighted per column.}%
\label{tab:supp:fusion}
\end{table}

\paragraph{Comparison with depth-fusion methods.}
We evaluate against the depth-fusion methods FineRecon~\cite{stier23finerecon:} and Murre~\cite{guo25multi-view} in multi-view settings and achieve a higher F1 and recall (\cref{tab:supp:fusion}).

\label{supp:results:tnt_chunks_mv}
\begin{table}[!htbp]
\centering
\small
\setlength{\tabcolsep}{6pt}
\begin{tabular}{lcc}
\toprule
Chunks & F1$\uparrow$ & Rec$\uparrow$ \\
\midrule
Single chunk & 0.862 & 0.804 \\
$2{\times}1{\times}2$ & 0.873 & 0.848 \\
$3{\times}1{\times}3$ & 0.886 & 0.857 \\
\bottomrule
\end{tabular}
\caption{\textbf{Chunked generation with 16 views on Tanks and Temples.} More number of chunks ($x\times y \times z$) moderately improve F1 and recall, with $y$-up and $z$ as the forward axis.}%
\label{tab:supp:tnt_chunks_mv}
\end{table}

\paragraph{Chunked generation with multiple views.}
With multiple input views, chunking moderately improves F1 and recall (\cref{tab:supp:tnt_chunks_mv}) and recovers finer local detail (\cref{fig:chunking_qual,fig:supp:chunking_wild}).

\section{Additional Qualitative Results}%
\label{supp:qual}

\begin{figure*}[!tp]
\centering
\includegraphics[width=0.9\linewidth]{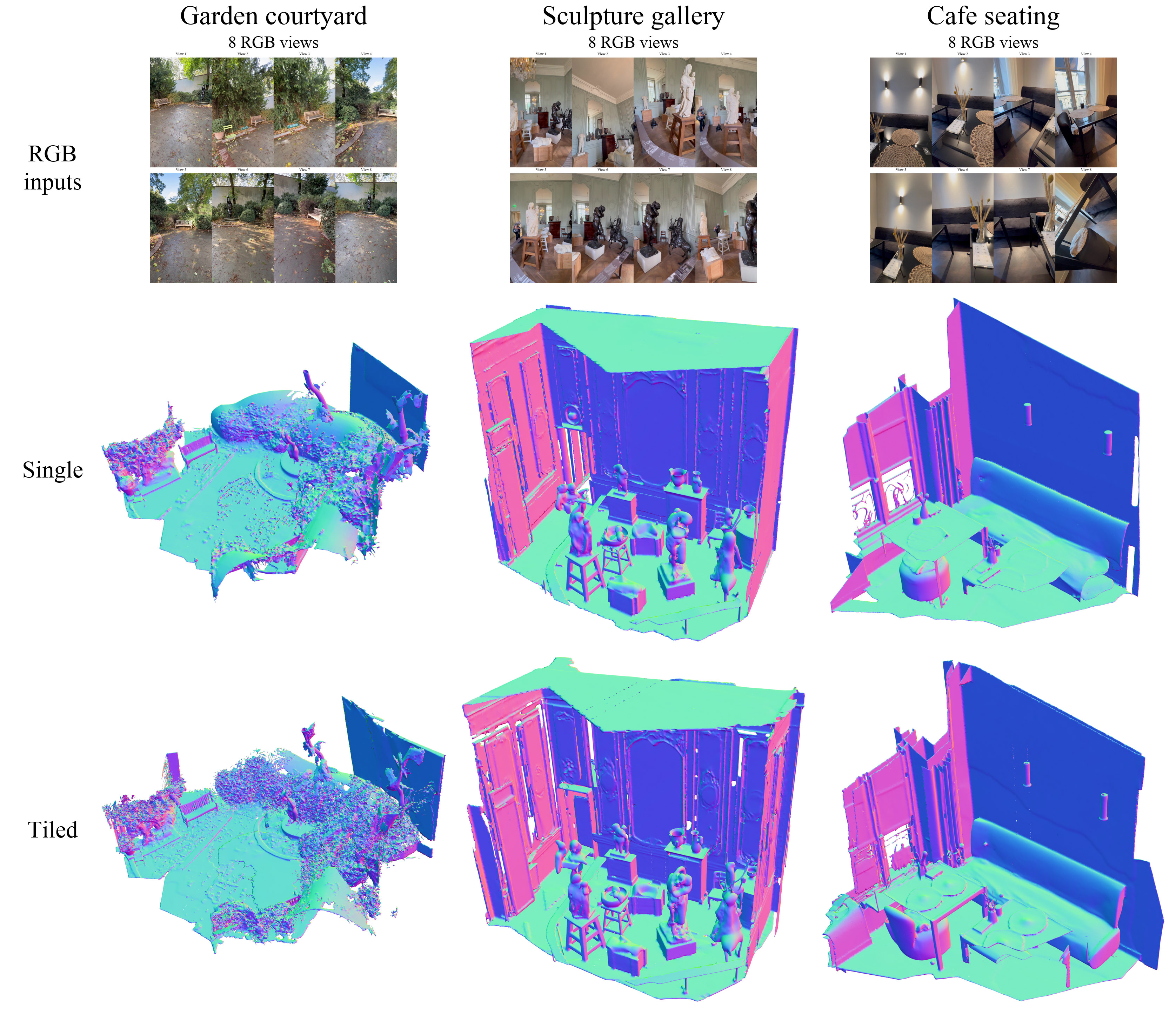}
\caption{\textbf{Single-chunk and multi-chunk inference} on scenes casually captured by the authors, from $8$ input views (normal-shaded).
Multi-chunk inference recovers finer local detail, \eg, the foliage and bench details in the garden courtyard and the table plates in the cafe scene.}%
\label{fig:supp:chunking_wild}
\end{figure*}
\begin{figure*}
\centering
\includegraphics[width=\linewidth]{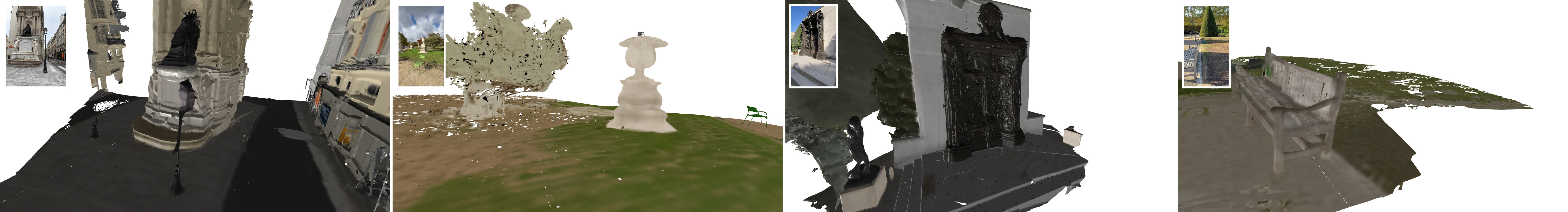}
\caption{\textbf{Textured reconstructions of casual outdoor captures from four RGB views.}
From left to right: monument, stone urn, relief gate, and garden benches.
Each panel shows a chunked reconstruction textured by the multi-view material DiT; the top-left inset is one of the input photographs.
Render viewpoints emphasize the depicted objects while retaining surrounding context.
\method produces complete textured scenes, including thin structures such as the lamp post and the bench.
Input photographs were captured by the authors.}%
\label{fig:supp:textured_selected}
\end{figure*}
\begin{figure*}
\centering
\includegraphics[width=0.95\linewidth]{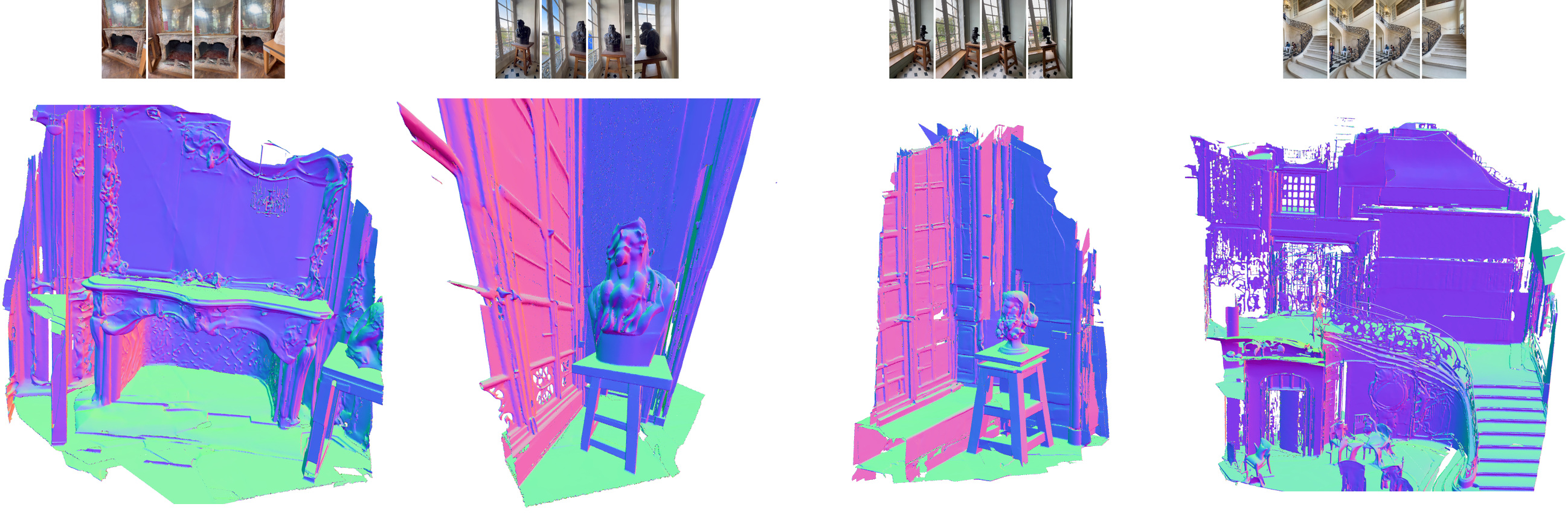}
\caption{\textbf{Indoor reconstructions from four RGB views.}
From left to right: marble fireplace, balcony bust, window bust, and grand staircase.
Each example shows the four input photographs above a normal-shaded chunked reconstruction; the render viewpoints are selected for qualitative inspection.
\method recovers fine details such as the carved fireplace, the busts, and the staircase balustrade, along with the surrounding walls and floor.
Input photographs were captured by the authors.}%
\label{fig:supp:indoor_selected}
\end{figure*}

 We show some additional qualitative results for our method on scenes from ETH3D~\cite{schops2017multi} and Mip-NeRF 360~\cite{barron22mip-nerf} in~\cref{fig:supp:conf_aug} and self-photographed casually captured indoor and outdoor scenes in \cref{fig:supp:chunking_wild}. \Cref{fig:supp:textured_selected} and \Cref{fig:supp:indoor_selected} show reconstructions for outdoor and indoor scenes respectively, each generated from four casually captured RGB views.


\section{Implementation Details}
\label{supp:details}
\subsection{Data Processing}%
\label{supp:data}

\Cref{sec:method:data} summarizes how training targets are built; here we give the source-specific details.
Large artist-made assets are first split into rooms or regions.
View crops use the source cameras and GT depth renders, and distinguish object instances (\eg, furniture, vehicles, vegetation) from structural surfaces (\eg, walls, floors, roads, terrain) using source annotations or object names.

\begin{figure}[t]
\centering
\includegraphics[width=\linewidth]{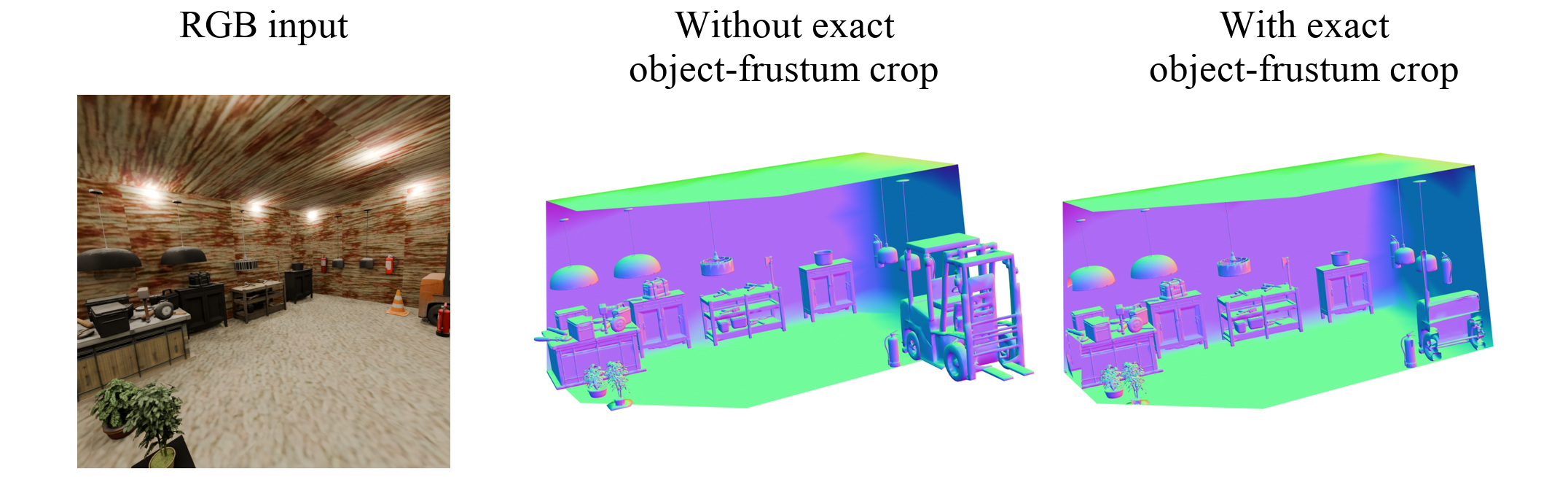}
\caption{\textbf{Object-frustum cropping} of an indoor training target from SAGE-10K~\cite{xia26sage:} (normal-shaded).
Without exact cropping, an object only partly inside the frustum, such as the forklift on the right, is kept whole and extends beyond the region depicted in the image.
Clipping objects to the camera frustum keeps only the part supported by the image, while retaining occluded surfaces inside the frustum.}%
\label{fig:supp:frustum_crop}
\end{figure}

\paragraph{Indoor targets.}
\label{supp:data:indoor}
For artist-made interiors, rays cast from the camera estimate the room's floor, ceiling, and footprint, which removes adjacent rooms and other floors; SAGE room shells are instead trimmed to the room interior.
Redundant hidden wall layers and unsupported slabs above the ceiling are removed.
Objects are kept if at least $10\%$ of their surface lies in the frustum and at least $25$ of their pixels are visible, then clipped to the frustum, keeping occluded parts such as a chair's hidden legs but discarding large hidden disconnected pieces (\cref{fig:supp:frustum_crop}).

\begin{figure}[!h]
\centering
\includegraphics[width=\linewidth]{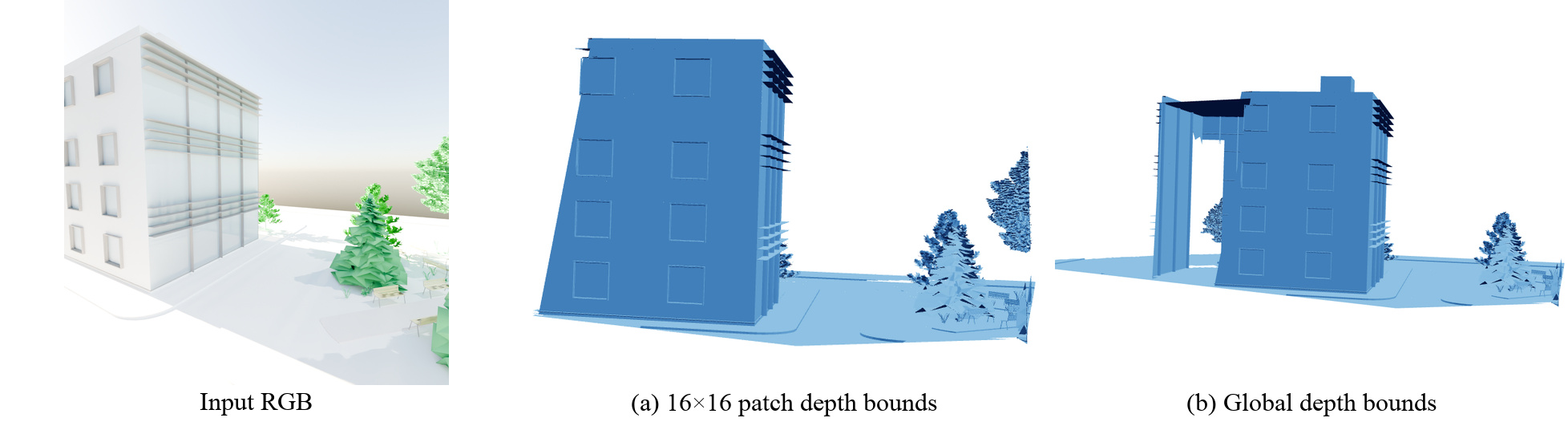}
\caption{\textbf{Patch-based versus global depth bounds for outdoor cropping.}
(a) Patch-based depth bounds constrain the target geometry to regions supported by the image, whereas (b) a single global depth bound can retain geometry that the image does not support.}%
\label{fig:supp:patch_global_bounds}
\end{figure}

\paragraph{Outdoor targets.}
\label{supp:data:outdoor}
A single global depth bound is insufficient outdoors, so we divide the image into a $16\times16$ grid and assign each cell a radial depth limit of $1.02$ times its maximum sampled GT ray distance (\cref{fig:supp:patch_global_bounds}).
Objects in front of the visible structural depth are kept and clipped to these limits with their occluded geometry, while structural surfaces such as roads, terrain, and facades grow from their visible pieces within the neighboring patch limits, without carrying over entire buildings or landscapes.
Enclosed building interiors, small detached clusters, and radial slivers behind depth discontinuities are removed, small gaps are filled with nearby GT geometry, and a target mask records the pixels whose GT surface remains in the crop.
\begin{figure}[t]
\centering
\includegraphics[width=\linewidth]{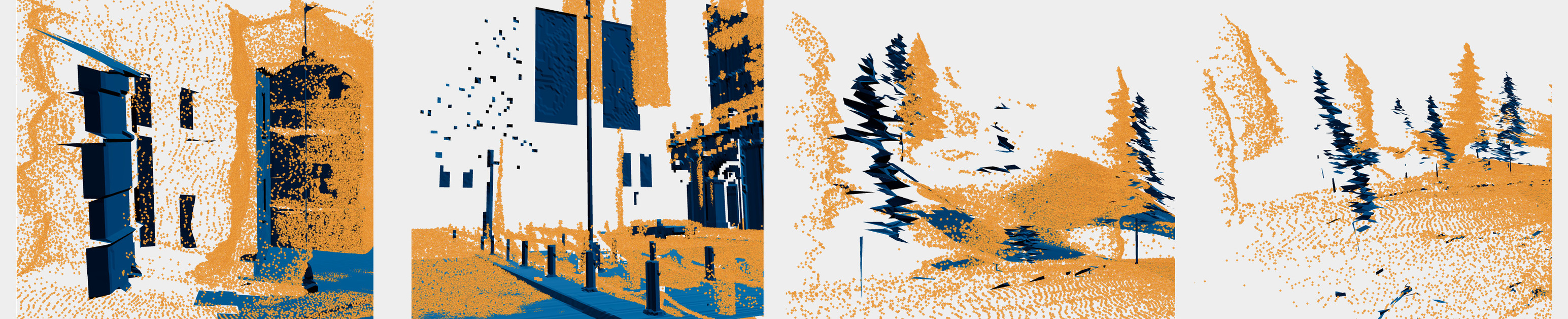}
\caption{\textbf{Residual misalignment between ground-truth meshes and reconstructed points in outdoor scenes.}
VGGT-$\Omega$ points (orange) are overlaid with the ground-truth meshes (blue) after global alignment.
Residual offsets remain visible at facades (col. 1), vegetation (col. 3, 4), and small structures on the ground (col. 2).
We therefore condition outdoor training on points unprojected from ground-truth depth.}%
\label{fig:supp:outdoor_alignment}
\end{figure}
\paragraph{Conditioning points and alignment.}
\label{supp:cond}
\label{supp:align}
Indoor conditioning uses all VGGT-$\Omega$ points of the selected views, capped per voxel by farthest-point sampling.
Outdoor conditioning unprojects GT depth (\cref{fig:supp:outdoor_alignment}), restricted to the target mask; its confidence is the sample's maximum VGGT-$\Omega$ confidence perturbed by Gaussian noise ($\sigma=0.02$ in bounded log-confidence space), and, as flying-pixel depth augmentation, with probability $0.1$, $5$--$10\%$ of each view's depth-edge pixels are moved along their rays (relative $\sigma=0.05$) with lowered confidence, simulating flying pixels at depth discontinuities.
Validation and inference use reconstructed points in both domains.
Indoor targets are aligned to the reconstructed points by the median GT-to-predicted depth ratio with one view and by a precomputed anisotropic ICP over all ten views otherwise; samples whose GT and reconstructed-point cubes have an intersection-over-union below $0.6$ are excluded during training.
The selected view crops are fused before encoding at $512^3$, since the encoders are not rotation-equivariant.
\Cref{fig:supp:conf_aug} shows the effect of point confidence and flying-pixel depth augmentation on outdoor scenes from ETH3D and Mip-NeRF 360.

\subsection{Model}%
\label{supp:arch}
\label{supp:train}
\label{supp:implementation}

\paragraph{Architecture.}
\label{sec:supp:pointvoxel}
\label{supp:camera}
\label{supp:texture}
We extend the TRELLIS.2~\cite{xiang25native} architecture by adding only the point-to-voxel encoder and the camera embedding of \cref{sec:method:arch}; VGGT-$\Omega$, DINOv3, and the VAEs stay frozen. 
Similar to TRELLIS.2, \method uses $R=16$ for structure and $R=32$ for geometry and material DiTs, and $L_G=30$ DiT blocks (\cref{fig:method}) for all the DiTs.
Each point has $31$ features: RGB, the bounded log-confidence $\hat c_i$, and a $27$-channel positional encoding that concatenates $\hat{\vect{x}}_i$ with sines and cosines at four frequencies per axis, logarithmically spaced from $2\pi/R$ to $\pi$.
Each voxel query encodes the voxel center with sines and cosines at frequencies $2^0,\ldots,2^{15}$, projected to $1024$ dimensions by a linear layer. The point-to-voxel encoder incorporates 3D point conditioning through $L_E = 4$ cross-attention blocks over at most $1024$ points per voxel selected by FPS. A zero-initialized FFN maps the resulting $1024$-dimensional features to the DiT width of $1536$, which are then added to the noise tokens projected to the DiT width through the linear input projection layer as shown in \cref{fig:method}.
The $2048$-dimensional VGGT-$\Omega$ camera token of each view is projected to 1024 dimensions through a two-layer MLP, with a zero-initialized final layer, and is added to the DINOv3 tokens of that view.
The material DiT keeps TRELLIS.2's appearance latents, with targets fused from the selected view crops of textured SAGE and artist-made scenes.

\paragraph{Training.}
Our training set contains $119{,}398$ reference views ($98{,}730$ indoor and $20{,}668$ outdoor) from $4{,}974$ SAGE scenes, $4{,}899$ artist-made rooms, $441$ Infinigen scenes, and $1{,}722$ artist-made outdoor regions. 
We use AdamW with learning rate $5\times10^{-5}$ and $300$ warm-up updates, a global batch of $192$ on $24$ GPUs, and bfloat16 mixed precision. 

\paragraph{VGGT-$\Omega$ precomputation for training.} VGGT-$\Omega$ predicts geometry in the frame of its first input image, so we precompute it once per possible reference view: for each 10-view training scene, we run it 10 times, each with a different view first. A training sample consists of a reference view and a random subset of other views; its conditioning points are unprojected from the run starting with that reference view, using only the selected views.

\paragraph{Inference.}
\label{supp:inference}
\label{supp:mesh_processing}
\label{supp:inference:texture}
Each DiT is sampled with $12$ Euler steps and classifier-free guidance (weight $7.5$ for structure and geometry, $3$ for material), in a cube bounding the reconstructed points with confidence $c\ge2$, padded by $2\%$ on each side.
We then apply the mesh repair of TRELLIS.2 and GenRecon~\cite{schmid26genrecon:}, followed by TRELLIS.2's UV baking. The resulting textures mainly capture albedo and, in some cases, metallicity. On an A100 GPU, single-chunk inference takes 30--60 seconds, while 9 chunks take 110--160 seconds. Peak GPU memory usage is 20 GB for the structure DiT and 22 GB for the geometry DiT. 
\paragraph{Chunked inference.}
\label{supp:chunking}
\label{supp:chunking:mesh}
The single-view T\&T configuration uses $3\times1\times3$ overlapping cubes, with points sampled from a first single-chunk mesh added to the structure conditioning as completion context.
With multiple views, each chunk takes the view that best covers it as reference.
Chunk occupancies are merged by their maximum logit, geometry velocities are averaged in overlaps at every sampling step, and mesh repair runs per chunk.
\Cref{fig:supp:chunking_wild} compares single-chunk and multi-chunk inference on casually captured indoor and outdoor scenes with $8$ input views: multi-chunk inference recovers finer local detail, such as vegetation and small objects. %

\begin{table*}
\centering
{\footnotesize\setlength{\tabcolsep}{2.5pt}\setlength{\aboverulesep}{0pt}\setlength{\belowrulesep}{0pt}\renewcommand{\arraystretch}{1.05}%
\begin{tabular}{lcccccccccccccccc}
\toprule
& \multicolumn{6}{c}{SCRREAM} & \multicolumn{6}{c}{ScanNet++} & \multicolumn{4}{c}{T\&T} \\
\cmidrule(lr){2-7} \cmidrule(lr){8-13} \cmidrule(lr){14-17}
& \multicolumn{2}{c}{1-view} & \multicolumn{2}{c}{8-view} & \multicolumn{2}{c}{16-view} & \multicolumn{2}{c}{1-view} & \multicolumn{2}{c}{8-view} & \multicolumn{2}{c}{16-view} & \multicolumn{2}{c}{1-view} & \multicolumn{2}{c}{16-view} \\
Method & F1$\uparrow$ & Rec$\uparrow$ & F1$\uparrow$ & Rec$\uparrow$ & F1$\uparrow$ & Rec$\uparrow$ & F1$\uparrow$ & Rec$\uparrow$ & F1$\uparrow$ & Rec$\uparrow$ & F1$\uparrow$ & Rec$\uparrow$ & F1$\uparrow$ & Rec$\uparrow$ & F1$\uparrow$ & Rec$\uparrow$ \\
\midrule

WTracing~\cite{zhang26world} & 0.390 & 0.618 & NA & NA & NA & NA & 0.617 & 0.575 & NA & NA & NA & NA & \first{0.520} & \first{0.403} & NA & NA \\
VolFill~\cite{ngo26volfill:} & \first{0.694} & \first{0.771} & NA & NA & NA & NA & \textcolor{gray}{0.801$^\ddagger$} & \textcolor{gray}{0.760$^\ddagger$} & NA & NA & NA & NA & \third{0.458} & \third{0.351} & NA & NA \\
BuildRome~\cite{yenphraphai26building} & \third{0.647} & \second{0.735} & NA & NA & NA & NA & \first{0.741} & \first{0.678} & NA & NA & NA & NA & -- & -- & NA & NA \\
GPT-6.1 (Sol) & -- & -- & 0.547 & 0.536 & 0.566 & 0.556 & -- & -- & -- & -- & 0.521 & 0.472 & -- & -- & 0.671 & 0.583 \\
Surflo~\cite{guedon26surflo:} & NA & NA & 0.603 & 0.589 & 0.676 & 0.668 & NA & NA & 0.750 & \third{0.697} & 0.742 & 0.692 & NA & NA & \second{0.809} & \second{0.768} \\
FineRecon~\cite{stier23finerecon:} & -- & -- & 0.682 & 0.720 & 0.734 & \third{0.810} & -- & -- & 0.752 & 0.654 & 0.775 & 0.678 & -- & -- & \third{0.751} & \third{0.634} \\
Murre~\cite{guo25multi-view} & -- & -- & \third{0.755} & 0.682 & \third{0.847} & 0.781 & -- & -- & 0.733 & 0.657 & \third{0.794} & \third{0.723} & -- & -- & 0.580 & 0.450 \\
VGGT-$\Omega$~\cite{wang26vggt-omega} & 0.639 & 0.540 & \second{0.796} & \third{0.723} & \second{0.863} & 0.806 & \third{0.697} & \third{0.592} & \third{0.767} & 0.672 & 0.768 & 0.676 & -- & -- & -- & -- \\
GenRecon~\cite{schmid26genrecon:} & 0.515 & 0.647 & 0.751 & \first{0.914} & 0.766 & \first{0.947} & 0.561 & 0.508 & \second{0.807} & \second{0.762} & \second{0.840} & \second{0.803} & -- & -- & 0.634 & 0.575 \\

\bf Ours & \second{0.677} & \third{0.676} & \first{0.852} & \second{0.879} & \first{0.894} & \second{0.940} & \second{0.701} & \second{0.629} & \first{0.858} & \first{0.807} & \first{0.873} & \first{0.832} & \second{0.518} & \second{0.393} & \first{0.860} & \first{0.794} \\

\bottomrule
\end{tabular}}
\caption{\textbf{Results with isotropic alignment.}
Same comparison as \cref{tab:nviews_scrream_scannetpp}, but each reconstruction is aligned to the ground truth with a similarity transform refined by isotropic instead of anisotropic ICP\@; \method still achieves the highest F1 in all multi-view settings, and is competitive with single-view methods.
\hlbox{tabfirst}{Best}, \hlbox{tabsecond}{second}, and \hlbox{tabthird}{third} results are highlighted per column.}%
\label{tab:supp:isotropic}
\end{table*}

\subsection{Evaluation}%
\label{supp:eval}

\paragraph{Region, alignment, and metrics.}
We evaluate within the union of the input views' frusta, keeping points with depth
$z_{\text{near}} \leq z \leq z_{\text{far}}$ along at least one input view's optical axis, where
$z_{\text{near}} = 0.05$\,m for indoor scenes and $0.05$ in reconstruction units for T\&T.
$z_{\text{far}}$ is the diagonal of the axis-aligned bounding box of the GT and the input
camera centres (of the GT alone for T\&T). For T\&T, the region is further restricted to a
per-scene sphere centred at the median input point, with radius $1.1$--$2.7\times$ the
median distance of the input points to that centre, following~\cite{guedon26surflo:}.
We sample at most $99{,}999$ points per mesh, voxel-downsampled at $10^{-3}d$, where $d$ is the GT bounding-box diagonal within this region.
Predictions are initialized with a similarity transform (from camera centers with multiple views, from reference-depth ratios with one view) and refined by anisotropic ICP with a per-axis scale, to match the depth points rendered from the input views.
Precision and recall are the fractions of predicted and GT samples within $0.01d$ of the other set; F1 is averaged over inputs, with failures scored zero.
Hole-aware precision ignores unmatched predictions that are not contradicted by observed
free space. A prediction is contradicted only if some input view sees it in front of the
GT surface by more than $\max(0.02\,\text{m}, 0.01z)$, at camera depth $z$; all other
unmatched samples lie in scan holes or occlusions and cannot be judged. Hole-aware F1
combines this precision with the standard recall. We use it for ScanNet++ and T\&T, whose
ground truths are incomplete.

\paragraph{Completed Tanks and Temples reference.}
\label{supp:eval:tnt}
We complete the meshes of the six T\&T scenes with MoGe-3~\cite{kong26moge-3:} depth of the registered capture images. In each view, MoGe-3 depth, scaled to the lidar and filtered, fills only the pixels not covered by the FARO scan, and the merged depth maps are fused in one TSDF that weights lidar and MoGe-3 depth $3{:}1$. Monocularly completed surfaces are thus estimates, limited to regions missing from the scan.
The single-view protocol evaluates eight views individually per scene on SCRREAM and ScanNet++ ($88$ and $160$ samples) and four on T\&T ($24$ samples).

\paragraph{Meshing point-based baselines.}
\label{supp:baseline_meshing}
VGGT-$\Omega$ depth maps are fused by TSDF after removing the lowest $10\%$ of confidences, and triangles without depth support or with long edges are removed.
VolFill's unsigned distance field is meshed by marching cubes, and Surflo uses its native mesh extractor, which only supports multi-view settings.
World Tracing points, as well as the single-view Surflo, VolFill-point, and VGGT-point variants, are meshed from a narrow-band unsigned distance field, with vertices snapped to the input points.

\paragraph{Gravity alignment for GenRecon.}
\label{supp:eval:gravity}
GenRecon struggles if the $z$ axis of its input points, which it uses for chunking, is not vertical in the world frame.
We thus gravity-align the VGGT-$\Omega$ point clouds, unprojected from the same depth maps as our method with raw confidence $c\ge2$, by estimating the vertical axis from the scene's Manhattan frame, without using ground truth.
We estimate the Manhattan frame as the dominant direction of the point normals, estimated by local PCA, completed by two orthogonal directions.
The mean up-vector of the input camera poses only selects which of these Manhattan axes is vertical, and its sign.
This assumes that the mean camera up-vector is closer to the vertical than to either horizontal axis, which holds when the cameras are tilted by less than $45^\circ$, as in typical handheld captures.
We rotate the points and cameras so that this axis is $+z$ (following GenRecon up axis convention) and move the floor to $z=0$, keeping the scale unchanged.

\paragraph{Agent baseline.}
\label{supp:astra}
GPT-6.1 (Sol) receives only the input RGB images, estimates cameras and scale itself, and builds one Blender scene shared across all views, with at most two revision rounds. Using camera calibration or any other kind of ground truth is prohibited for GPT-6.1 (Sol). We also explicitly ask the model to not look up CAD models on the internet. Appearance-only backdrop planes generated by GPT-6.1 (Sol) are excluded from evaluation. A run takes about $30$ minutes, including reasoning, code generation, Blender execution, and render comparison.

\label{supp:results:isotropic}
\paragraph{Isotropic alignment.}
\Cref{tab:supp:isotropic} repeats the main comparison, together with FineRecon and Murre, with isotropic instead of anisotropic ICP. With multiple views, we still achieve the best F1 in every setting. Isotropic ICP estimates a single global scale between the prediction and the ground truth, in addition to the rigid transform, whereas anisotropic ICP estimates an independent scale along each of the three axes.
\end{document}